\documentclass[11pt,a4paper]{article}
\usepackage{polyu-vclab}

\usepackage{amsmath,booktabs,multirow,nicefrac,wrapfig,makecell,subcaption,float,placeins,xspace}
\usepackage[numbers,sort&compress]{natbib}
\makeatletter
\DeclareRobustCommand\onedot{\futurelet\@let@token\@onedot}
\def\@onedot{\ifx\@let@token.\else.\null\fi\xspace}
\def\eg{\emph{e.g}\onedot} 
\def\ie{\emph{i.e}\onedot} 
\makeatother

\setEyebrow{PolyU VCLab\,\textbullet\,Preprint 2026}
\setReportTag{Visual Computing Lab\,\textperiodcentered\,The Hong Kong Polytechnic University}
\papertitle{VOVR: Effective Vision-Only Video Restoration}
\paperauthors{\centering%
  Yujing Sun\affilmark{1,2}\equalmark\quad
  Rongyuan Wu\affilmark{1,2}\equalmark\quad
  Lingchen Sun\affilmark{1,2}\quad
  Shuaizheng Liu\affilmark{1,2}\quad
  Zhengqiang Zhang\affilmark{1,2}\quad
  Lei Zhang\affilmark{1,2}\par%
}
\paperaffil{\centering%
  \affilmark{1}The Hong Kong Polytechnic University\quad
  \affilmark{2}OPPO Research Institute\par%
}
\papernotes{\centering\equalmark Equal contribution.\par}
\newcommand{\releasebadge}[2]{%
  \ifstrempty{#2}{\begingroup\renewcommand{\href}[2]{##2}\vclabbadgesolid{#1}{}\endgroup}{\vclabbadgesolid{#1}{#2}}}
\paperbadges{%
  \releasebadge{Project Page}{https://yjsunnn.github.io/VOVR-project/}\;%
  \releasebadge{Code}{https://github.com/PolyU-VCLab/VOVR}%
}

\renewenvironment{abstract}{\begin{vclabAbstract}\noindent\textbf{Abstract.}\;}{\end{vclabAbstract}}
\begin{document}
\maketitleVCLab

\begin{abstract}
Most existing generative video super-resolution (VSR) or video restoration (VR) methods are adapted from text-to-image (T2I) or text-to-video (T2V) diffusion models pretrained on large-scale text-visual data. However, these models often suffer from issues of temporal consistency (e.g., T2I-based methods) or detail synthesis (e.g., T2V-based methods). In addition, the synthesis-oriented nature of the T2I or T2V backbones, even finetuned on low-quality (LQ) and high-quality (HQ) paired data, can make it difficult to keep generated details faithfully constrained by the observed input. We investigate whether training a generative VR model purely on visual data offers an effective alternative to adapting these T2I/T2V backbones, and propose \textbf{VOVR}, a native \textbf{V}ision-\textbf{O}nly \textbf{V}ideo \textbf{R}estoration model. We first train a bidirectional video autoencoder (AE) to capture temporal context, reducing latent ambiguity and improving fine-detail reconstruction. Then, we extract visual features and motion cues from LQ videos using pretrained vision encoders (e.g., DINOv2) and optical flow networks, and use them as visually grounded conditions to guide the diffusion transformer (DiT), anchoring the generation to the LQ input for detail-rich and temporally coherent restoration. 
Extensive experiments demonstrate that VOVR achieves strong video quality compared with state-of-the-art generative VSR/VR methods, restoring rich spatial details with temporal coherence, all with one-step inference.  Code can be found at https://github.com/PolyU-VCLab/VOVR.
\end{abstract}

\section{Introduction}
Classical video restoration (VR) methods \citep{wang2019edvr, chan2022basicvsr++,cao2021vrt, liu2022learning} generally assume specific degradations (\eg, bicubic downsampling, Gaussian noise, Gaussian blur) on the low-quality (LQ) video inputs, yet the trained models can hardly be applied to real-world LQ videos, which often undergo complex and heavy degradations that mix noise, blur, scaling, compression, \textit{etc.} \citep{yang2021realvsr, wei2023realbsr}. Generative VR methods provide an alternative way to reconstruct high-quality (HQ) videos from LQ inputs under real-world degradations. A representative line of research under such settings is generative video super-resolution (VSR) \citep{zhou2024upscale, yang2024motion, sun2025one, xie2025star, chen2025dove, zhuang2025flashvsr}, where the LQ video undergoes mixed  and high-order degradations \citep{wang2021realesrgan, chan2022realbasicvsr}. In this paper, we treat generative VR and VSR as the same problem for the convenience of discussion, since many generative VSR methods \citep{xie2025star, chen2025dove, sun2025one, chen_STCDiT, zhuang2025flashvsr} interpolate the LQ video to the target resolution to restore the details.

\begin{figure*}[t]
  \centering
  \includegraphics[width=0.91\linewidth]{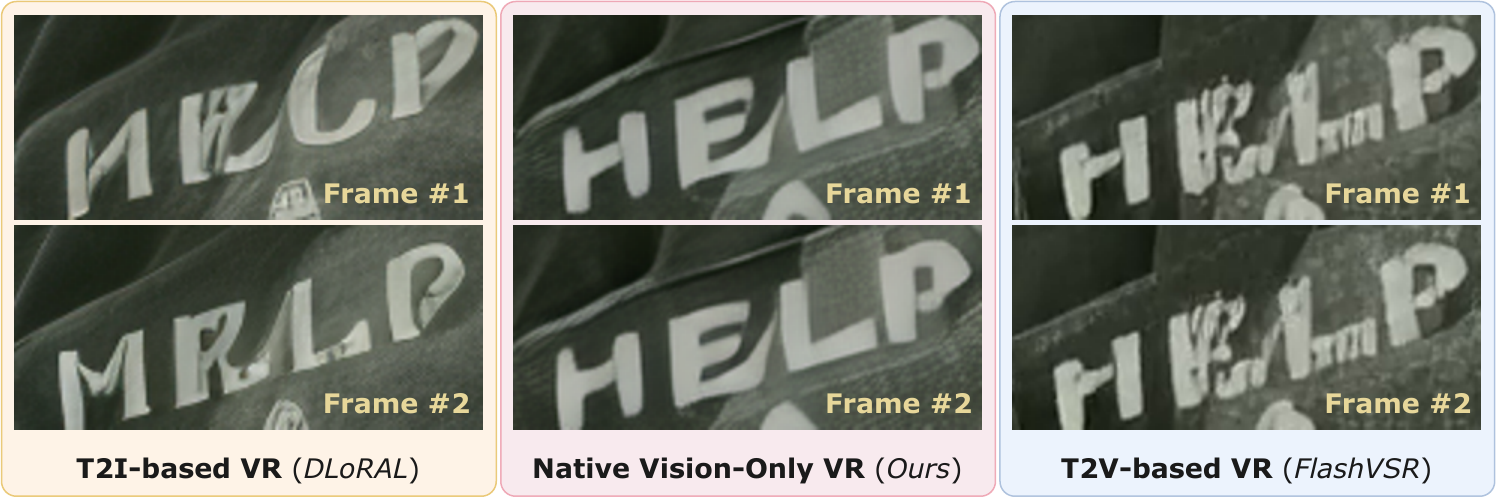}
  \vspace{-2mm}
  \caption{
    \textbf{Visual comparison of generative VR methods}. T2I-based and T2V-based methods often suffer from temporal inconsistency and distorted details, while our native VOVR achieves both rich spatial details and temporal coherence.
  }
  \label{fig:intro_overview}
  \vspace{-3mm}
\end{figure*}

Early generative VR/VSR models are mostly generative adversarial network (GAN)-based methods~\citep{ledig2017photo}, which employ adversarial loss during training to encourage realistic detail restoration \citep{bulat2018superfan, menon2020pulse, bulat2018learnagan, xu2024videogigagan}. However, adversarial training is unstable when applied to complex real-world degradations, often leading to unnatural artifacts. More recently, diffusion models have significantly advanced generative restoration. Mainstream methods~\citep{zhou2024upscale, yang2024motion, sun2025one, wang2025seedvr, chen2025dove, zhuang2025flashvsr} are typically built on pretrained text-driven diffusion backbones, including text-to-image (T2I) models (\eg, Stable Diffusion~\citep{rombach2022high}) and text-to-video (T2V) models (\eg, CogVideoX~\citep{yang2024cogvideox} and Wan~\citep{wan2025wan}). To steer the pretrained T2I/T2V backbone toward restoration, these methods generally inject the LQ input through auxiliary conditional control~\citep{zhou2024upscale, yang2024motion, xie2025star} or latent modulation~\citep{chen2025dove, sun2025one, zhuang2025flashvsr}. Consequently, T2I-based approaches~\citep{zhou2024upscale, yang2024motion, sun2025one} can produce rich per-frame details but suffer from temporal inconsistency due to the lack of temporal modeling during backbone pretraining, even if dedicated temporal modules are introduced to compensate (see left part of Fig.~\ref{fig:intro_overview}). By contrast, T2V-based approaches~\citep{wang2025seedvr, chen2025dove, zhuang2025flashvsr} benefit from temporal priors acquired through video diffusion training and thus achieve smoother motion, yet sacrifice fine-grained spatial details (see right part of Fig.~\ref{fig:intro_overview}). Strategies such as mixed image-video training \citep{chen2025dove, zhuang2025flashvsr} have been explored to alleviate the problem, but the recovered details still lag behind their T2I-based counterparts.

The above problems arise mainly from the mismatch between the objectives of pretrained T2I/T2V backbones and VR models. The T2I/T2V backbones are optimized for open-ended synthesis with the aim of generating visually plausible and diverse content. In contrast, VR is a highly constrained, input-conditioned restoration task. The degraded videos already provide the essential contents and motion trajectories, and the goal is to faithfully recover lost details rather than hallucinating new content. Due to this discrepancy, when adapting synthesis-oriented T2I/T2V backbones for restoration, the strong generative priors may overwhelm the input conditions, synthesizing inconsistent details across frames. To address these issues, in this work we propose \textbf{VOVR}, a native \textbf{V}ision-\textbf{O}nly \textbf{V}ideo \textbf{R}estoration model, which is trained purely on visual data. VOVR learns restoration-oriented generative priors from scratch by denoising HQ video conditioned on their degraded LQ counterparts. Through large-scale training, VOVR can capture HQ distributions to reproduce sharp textures, faithful motion, and temporally consistent details while avoiding the cross-modal misalignment.

\begin{wrapfigure}{r}{3.28125in}
\vspace{-\intextsep}
  \centering
  \includegraphics[width=0.9\linewidth]{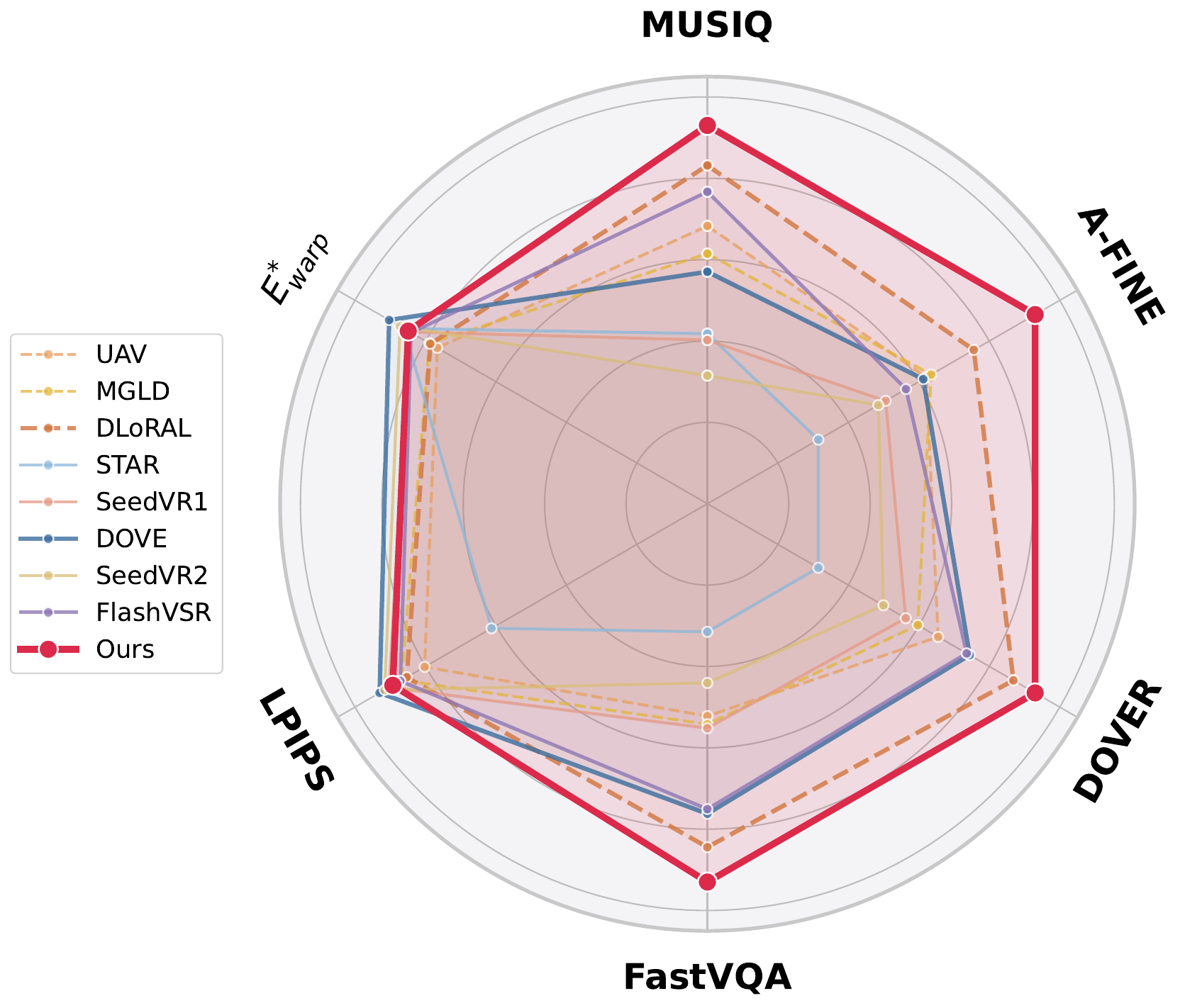}
  \caption{\textbf{Performance comparison of generative VR methods} on spatial quality and temporal consistency.}
  \label{fig:intro_performance}

\end{wrapfigure}
Specifically, VOVR consists of a dedicated autoencoder (AE) and a diffusion transformer (DiT) tailored to VR. Prior methods~\citep{zhou2024upscale, chen2025dove, wang2025seedvr, zhuang2025flashvsr} typically adopt image or causal video variational autoencoders (VAEs), both lacking full temporal context in the latent space. However, in VR we can leverage both past and future information to enhance each frame. We therefore introduce a bidirectional AE to capture richer temporal dependencies. 
On the other hand, existing VR methods~\citep{chen2025dove, sun2025one, zhuang2025flashvsr} often retain text-aligned high-level semantic representations inherited from pretrained T2I/T2V backbones, whereas restoration is naturally grounded in the visual content and motion of the observed LQ video.   We therefore condition the generative process on robust visual features and explicit motion trajectories extracted from the LQ input using a pretrained vision encoder (\ie, DINOv2~\citep{oquab2023dinov2}) and an optical flow network (\ie, Unimatch~\citep{unimatch}), promoting detail recovery under strong spatio-temporal constraints (see middle part of Fig.~\ref{fig:intro_overview}).
To support the training of VOVR, we curate a large-scale, high-quality dataset comprising 90M images and 3M video clips across various scenes and motion patterns. Following prior works~\citep{wan2025wan, wang2025seedvr}, we adopt a progressive training strategy that transitions from images to videos, from low to high resolutions, and from short to long temporal clips (see training details in the \textbf{Supplementary Material}). As shown in Fig.~\ref{fig:intro_performance}, VOVR achieves a strong balance between spatial quality and temporal consistency. 

Our main contributions are summarized as follows. First, we propose a new generative VR training framework that learns from purely visual data, providing an alternative to adapting pretrained T2I/T2V backbones. Second, we introduce a tailored architecture comprising a bidirectional AE and a restoration-oriented DiT, anchoring the generation to the degraded input through explicit structural, semantic, and motion cues. Finally, VOVR achieves highly competitive or even better VR performance with rich spatial details and robust temporal coherence, all with one-step inference.

\section{Related Work}
\noindent\textbf{Real-World VSR/VR.} 
Classical VSR/VR methods~\citep{wang2019edvr, fuoli2019duf, li2020mucan} typically assume simple and specific degradations (\textit{e.g.}, bicubic downsampling), leading to a significant gap on real-world videos. To bridge this gap, prior works either collect real-world LQ-HQ pairs~\citep{yang2021realvsr,wei2023realbsr} to train the model, or develop realistic degradation pipelines~\citep{chan2022realbasicvsr} to synthesize training data, or improve robustness through architectural designs~\citep{chan2021basicvsr,chan2022basicvsr++}. Nevertheless, these approaches still produce over-smoothed results under complex real-world degradations. On the other hand, adversarial training can improve video sharpness but often introduces visible artifacts~\citep{chan2022realbasicvsr, xu2024videogigagan}.

\vspace{+1mm}
\noindent\textbf{Diffusion-based VSR/VR.} 
Recent generative VSR/VR methods mainly adapt pretrained text-driven diffusion backbones. T2I (\eg, Stable Diffusion~\citep{rombach2022high}) -based methods, such as Upscale-A-Video~\citep{zhou2024upscale}, MGLD~\citep{yang2024motion} and DLoRAL~\citep{sun2025one}, leverage strong image priors but require additional temporal modeling.  Another line of research~\citep{wang2025seedvr, wang2025seedvr2, xie2025star, chen2025dove, zhuang2025flashvsr} acquires temporal priors through video training. SeedVR~\citep{wang2025seedvr} trains a causal video VAE and performs video diffusion training. Other T2V-based methods~\citep{xie2025star, chen2025dove, zhuang2025flashvsr} directly adapt pretrained T2V models (\eg, CogVideoX~\citep{yang2024cogvideox}, Wan~\citep{wan2025wan}). These methods inherit stronger temporal priors but often sacrifice fine-grained spatial details. Various detail-enhancement modules and mixed image-video training strategies have been explored to alleviate this trade-off \citep{chen2025dove, zhuang2025flashvsr}. However, they remain largely influenced by the synthesis-oriented priors inherited from pretrained backbones.

\vspace{+1mm}
\noindent\textbf{Vision-Only Generative Restoration.}
Diffusion-based image super-resolution (SR) methods~\citep{sr3,li2022srdiff,yue2023resshift,wang2023sinsr} show that visual restoration can be achieved without text supervision. More recently, VOSR~\citep{wu2026vosr} further incorporates visual semantic features from pretrained vision encoders to improve image-level restoration quality. However, all of these methods are designed for single images without considering inter-frame motion and temporal consistency. Video restoration poses fundamentally different challenges: the model needs to simultaneously handle temporal dynamics, maintain cross-frame coherence, and recover spatial details.   In this work, we propose VOVR, a vision-only model for video restoration, by introducing a bidirectional AE for enriched latent representation and a restoration-oriented DiT conditioned on explicit motion and visual cues.

\section{Methodology}
\begin{figure*}[t]
    \centering
    \includegraphics[width=0.95\linewidth]{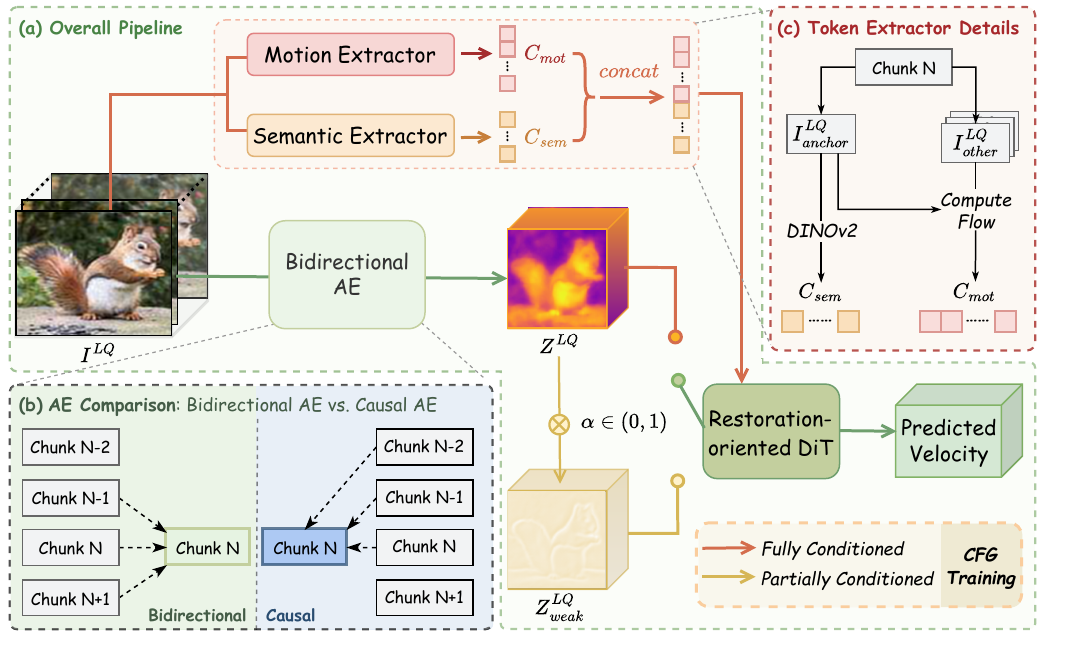}
    \vspace{-4mm}
    \caption{\textbf{Overview of VOVR}. (a)~Overall pipeline. Given an LQ video, VOVR extracts structural latent $z^{\mathrm{LQ}}$, semantic tokens $c_{\mathrm{sem}}$ and motion tokens $c_{\mathrm{mot}}$, and injects them into a restoration-oriented DiT for velocity prediction. A partially conditioned guidance with weakened $z^{\mathrm{LQ}}_{\mathrm{weak}}$ replaces the unconditional branch to keep outputs input-anchored. (b)~Bidirectional vs.\ causal AE: unlike causal AE that only sees preceding chunks, our bidirectional AE leverages both past and future contexts. (c)~Token extractors: $c_{\mathrm{sem}}$ is from the anchor frame of each chunk via DINOv2; $c_{\mathrm{mot}}$ is from the optical flow between the anchor and remaining frames.}
    \label{fig:pipeline}
    \vspace{-10pt}
\end{figure*}

\subsection{Preliminary}
\label{sec:preliminary}
\noindent\textbf{Latent Diffusion Formulation}.
Latent diffusion models~\citep{rombach2022high} operate in the compressed latent space of a VAE. In VOVR, we instead train an AE without KL regularization. Given an HQ video $\mathbf{I}^{\mathrm{HQ}} = \{I_n^{\mathrm{HQ}}\}_{n=1}^{N}$, the AE encoder $\mathcal{E}$ maps it to a latent code $z_0 = \mathcal{E}(\mathbf{I}^{\mathrm{HQ}})$. Rectified flow~\citep{liu2022flow} defines a straight-line interpolation between $z_0$ and Gaussian noise $z_1 \sim \mathcal{N}(0, \mathbf{I})$:
$z_t = (1 - t)\, z_0 + t\, z_1, t \in [0, 1]$.
A denoising network $v_\theta$ is trained using the following loss
\begin{equation}
\mathcal{L} = \mathbb{E}_{z_0, z_1, t} \left[ \left\| v_\theta(z_t, t, c) - (z_1 - z_0) \right\|_2^2 \right]
\end{equation}
to predict the velocity field $v_t = z_1 - z_0$ from the noisy latent $z_t$, the timestep $t$, and a task-specific condition $c$.
At inference, starting from $z_1 \sim \mathcal{N}(0, \mathbf{I})$, the learned velocity field is numerically integrated to recover $z_0$, which is then decoded by the AE decoder $\mathcal{D}$ to produce the output. In our VOVR, $z_0$ corresponds to the latent of the HQ video, and $c$ is derived from the LQ input.

\vspace{+1mm}
\noindent\textbf{Classifier-Free Guidance} (CFG)~\citep{Ho2022ClassifierFreeDG} enables guidance without an external classifier by randomly dropping the condition $c$ during training, allowing the same network to learn both a conditional prediction $v_\theta(z_t, t, c)$ and an unconditional prediction $v_\theta(z_t, t, \varnothing)$. In standard generation, the unconditional branch learns a condition-free data prior from the noisy latent alone. At inference, CFG extrapolates from this unconditional prediction toward the conditional one:
\begin{equation}
\label{eq:cfg_standard}
v_{\mathrm{cfg}} = v_\theta(z_t, t, \varnothing) + s \left( v_\theta(z_t, t, c) - v_\theta(z_t, t, \varnothing) \right),
\end{equation}
where $s$ is the guidance scale. However, this condition-free branch is not well suited for the restoration task, where the degraded input anchors the reconstruction. A natural remedy is to replace the unconditional branch with a partially conditioned branch that retains weakened structural cues of the LQ input~\citep{wu2026vosr}. We adopt this restoration-oriented CFG strategy and extend it to the video setting in Sec.~\ref{sec:framework}, incorporating temporal and motion-aware conditions.

\subsection{Model Architecture}
\label{sec:framework}

\noindent\textbf{Overall Framework}. 
As illustrated in Fig.~\ref{fig:pipeline}, given an LQ video $\mathbf{I}^{\mathrm{LQ}} = \{I_n^{\mathrm{LQ}}\}_{n=1}^{N}$, our goal is to recover its HQ counterpart $\mathbf{I}^{\mathrm{HQ}}$, which is expected to be perceptually realistic, temporally coherent, and content faithful. We first encode the LQ video with a 3D bidirectional AE encoder $\mathcal{E}$ to obtain the latent representation $z^{\mathrm{LQ}} = \mathcal{E}(\mathbf{I}^{\mathrm{LQ}})$, providing a temporally informed structural condition aligned with the noisy HQ latent $z_t$. In parallel, we extract semantic tokens $c_{\mathrm{sem}}$ with a pretrained vision encoder (\ie, DINOv2~\citep{oquab2023dinov2}) and motion tokens $c_{\mathrm{mot}}$ with a pretrained optical flow network (\ie, Unimatch~\citep{unimatch}). The former provides degradation-robust visual context, while the latter supplies explicit inter-frame correspondences. Together, these cues guide the DiT to denoise $z_t$ toward $z_0$: within each DiT block, $z^{\mathrm{LQ}}$ is concatenated with $z_t$ and processed via self-attention, while $c_{\mathrm{sem}}$ and $c_{\mathrm{mot}}$ are concatenated and injected via cross-attention, yielding the fully conditioned velocity prediction:
\begin{equation}
\label{eq:velocity}
\hat{v}_t = v_\theta\!\left(z_t, t, z^{\mathrm{LQ}}, c_{\mathrm{sem}}, c_{\mathrm{mot}}\right).
\end{equation}

To make the guidance better suited to restoration, we tailor CFG (Eq.~\ref{eq:cfg_standard}) by replacing the standard unconditional branch with a \emph{partially conditioned} branch, while referring to the standard conditional prediction (Eq.~\ref{eq:velocity}) as the \emph{fully conditioned} branch. Specifically, the partially conditioned branch keeps only a weakened structural input $z^{\mathrm{LQ}}_{\mathrm{weak}} = \alpha \cdot z^{\mathrm{LQ}}$ ($\alpha \in (0,1)$, empirically set to 0.05 following~\citep{wu2026vosr}) concatenated with $z_t$, dropping $c_{\mathrm{sem}}$ and $c_{\mathrm{mot}}$. Compared to the standard unconditional branch in CFG, this weakened conditioning preserves coarse structural cues from the LQ input, while allowing the model to refine missing details from HQ video priors. Meanwhile, the fully conditioned branch  constrains the prediction with $c_{\mathrm{sem}}$ and $c_{\mathrm{mot}}$, making the denoising trajectory adhere closely to the observed structure and dynamics. During training, we randomly sample either branch; during multi-step sampling, the guidance is computed as:
\begin{equation}
\label{eq:cfg_restore}
v_{\mathrm{cfg}}
= v_\theta(z_t, t, z^{\mathrm{LQ}}_{\mathrm{weak}})
+ s \Bigl(
v_\theta(z_t, t, z^{\mathrm{LQ}}, c_{\mathrm{sem}}, c_{\mathrm{mot}})
- v_\theta(z_t, t, z^{\mathrm{LQ}}_{\mathrm{weak}})
\Bigr).
\end{equation}
Under this formulation, VOVR is first trained as a multi-step rectified flow model with a progressive curriculum, and then distilled into a one-step generator for efficient inference. Both AE and DiT follow the architectural design of Wan2.1-1.3B~\citep{wan2025wan} but are trained from scratch, with restoration-specific modifications and training strategies detailed in the following subsections.

\vspace{+1mm}
\noindent\textbf{Bidirectional Video AE.}
Existing generative VR methods usually inherit the VAE from pretrained T2I or T2V backbones. The VAE of T2I-based methods~\citep{zhou2024upscale,yang2024motion,sun2025one} encodes frames independently, while the VAE of T2V-based methods~\citep{xie2025star,chen2025dove,wang2025seedvr2,zhuang2025flashvsr} considers temporal modeling but follows a strict causal protocol. As illustrated in Fig.~\ref{fig:pipeline}(b), where we denote the VAE temporal processing unit as Chunk~\citep{wan2025wan}, the latent of Chunk $N$ is constructed from Chunks $\leq N$, while Chunk $N+1$ is excluded. 
In offline VR, however, the whole degraded video is accessible, and cues for corrupted structures or textures in one frame may appear in either previous or subsequent frames. We therefore relax this generation-oriented restriction and let the AE exploit both preceding and subsequent contexts. As such bidirectional video AE is not available in common pretrained backbones adopted by representative VSR/VR models, we train it from scratch.

Specifically, we train the bidirectional AE following the overall architecture of the Wan2.1 VAE~\citep{wan2025wan}, but omit KL regularization and make two key modifications to remove the causal constraint. First, we replace causal temporal convolutions with non-causal temporal convolutions, so that each temporal kernel aggregates features from both past and future positions. Second, we extend the chunk-wise processing to incorporate both preceding and subsequent chunks. The same bidirectional encoder is used to obtain $z_0$ from the HQ video and $z^{\mathrm{LQ}}$ from the LQ video, providing full-context representations for both the HQ target and the LQ structural condition (see the reconstruction comparison in Tab.~\ref{tab:vae_reconstruction} and the downstream restoration ablation in Tab.~\ref{tab:ablation}).

\vspace{+1mm}
\noindent\textbf{Restoration-oriented DiT}.
Existing generative VR methods~\citep{xie2025star,wang2025seedvr,chen2025dove,zhuang2025flashvsr} typically inherit DiTs from pretrained T2I/T2V backbones designed for open-ended synthesis.
In VR, however, the LQ video is the primary condition, specifying the content, structural layout, and motion trajectories that the output should follow. We therefore remove the text-conditioning branch from the Wan2.1-1.3B DiT template and build a vision-only DiT grounded in three complementary conditions from the degraded video (Figs.~\ref{fig:pipeline}(a) and (c)). (1) \textbf{Structural condition $z^{\mathrm{LQ}}$}. The LQ latent $z^{\mathrm{LQ}}$ is concatenated with the noisy latent $z_t$, providing a spatially aligned anchor that preserves the coarse layout of the degraded input throughout denoising. (2) \textbf{Semantic tokens $c_{\mathrm{sem}}$}. Using the pretrained DINOv2~\citep{oquab2023dinov2} encoder, we extract intermediate-layer patch features from the anchor frame $\mathbf{I}^{\mathrm{LQ}}_{\mathrm{anchor}}$ (\ie, the first frame) of each temporal chunk, which retain more spatial details than final-layer features while remaining robust to degradation. The features are averaged over all chunks and projected by an MLP into a global semantic context $c_{\mathrm{sem}}$. We average rather than concatenate per-chunk features since fine-grained spatial details are already provided by the spatially aligned $z^{\mathrm{LQ}}$; concatenation would linearly increase the cross-attention token length with video duration without noticeable quality gain. (3) \textbf{Motion tokens $c_{\mathrm{mot}}$}. We estimate  optical flow from the LQ video using Unimatch~\citep{unimatch}, computing displacements of each frame relative to the anchor frame within each temporal chunk. The flow maps are spatially downsampled, flattened into token sequences, and linearly projected to obtain $c_{\mathrm{mot}}$. The contribution of each condition is analyzed in Tab.~\ref{tab:ablation}.

\subsection{Training Strategy}
\label{sec:training}

\noindent\textbf{Training Strategy.}
We adopt a progressive curriculum following~\citep{wan2025wan,wang2025seedvr}. Specifically, for the AE, we first train a 2D image AE that shares the spatial architecture with the target bidirectional 3D AE on image data.
We then inflate it into the bidirectional 3D AE, train it on 9-frame clips to introduce temporal modeling, and finally fine-tune it on high-quality videos of varying lengths to learn the ability to process videos of arbitrary length.
With the AE frozen, the DiT is trained in its latent space. We start with single-frame images at 256$\times$256 to learn the basic restoration mapping with large batches at low cost, then switch to mixed image-video training at 512$\times$512 with 5-frame clips for high-resolution detail synthesis, and finally extend to 9 and then 21 frames to strengthen long-range temporal consistency. This curriculum leads to rapid convergence and yields the multi-step VOVR model. More details are in \textbf{Supplementary Material}.

\vspace{+1mm}
\noindent\textbf{Distillation to One-Step Inference.}
For efficient deployment, we distill the multi-step model into a one-step generator via GAN-based distillation~\citep{wu2025omgsr}. The generator is initialized from the multi-step model and fine-tuned with LoRA~\citep{hu2022lora}. Given Gaussian noise $z_1$ and the visual conditions, it predicts the clean latent in a single step from $t=1$ to $t=0$. An $\ell_1$ loss and a perceptual loss on frozen DINOv3-ConvNeXt~\citep{simeoni2025dinov3} features encourage content fidelity and perceptual structure, while two adversarial objectives provide per-frame and video-level supervision: a 2D discriminator on frozen DINOv3-ConvNeXt features and a 3D discriminator on frozen V-JEPA2.1~\citep{murlabadia2026vjepa2_1} features, each with a lightweight trainable head. More training details and ablation study are provided in \textbf{Supplementary Material}.

\section{Experiment}
\subsection{Experimental Settings}

\begin{table*}[t]
\centering
\caption{\textbf{Quantitative comparison} of competing VR models across datasets. \textcolor{red}{\textbf{Red}} and \textcolor{blue}{\textbf{blue}} highlight the best and second-best results.}
\label{tab:new_comparison}
\vspace{-1mm}
\setlength{\tabcolsep}{3pt}
\renewcommand{\arraystretch}{1.2}
\resizebox{0.85\textwidth}{!}{
\begin{tabular}{|c|c||c|c|c||c|c|c|c|c||c|}
\hline
\multirow{2}{*}{Datasets} & \multirow{2}{*}{Metrics}
& \multicolumn{3}{c||}{T2I-based Methods}
& \multicolumn{5}{c||}{T2V-based Methods}
& Vision-Only \\
\cline{3-10}
& & UAV & MGLD & DLoRAL & STAR & SeedVR1 & DOVE & SeedVR2 & FlashVSR & Ours \\
\hline

\multirow{8}{*}{UDM10}
& PSNR $\uparrow$                    & 20.357 & 25.878 & 25.775 & 26.087 & 25.299 & \textcolor{red}{\textbf{27.439}} & \textcolor{blue}{\textbf{27.142}} & 24.869 & 26.346 \\  
& LPIPS $\downarrow$                 & 0.295 & 0.323 & 0.327 & 0.405 & 0.272 & \textcolor{red}{\textbf{0.240}} & \textcolor{blue}{\textbf{0.254}} & 0.279 & 0.266 \\  
& A-FINE $\downarrow$                & 40.124 & 42.593 & 39.489 & 48.452 & 46.143 & \textcolor{blue}{\textbf{34.922}} & 48.934 & 42.671 & \textcolor{red}{\textbf{34.594}} \\
& MUSIQ $\uparrow$                   & 64.496 & 58.881 & 65.618 & 38.490 & 56.008 & 61.626 & 50.179 & \textcolor{blue}{\textbf{67.219}} & \textcolor{red}{\textbf{67.528}} \\  
& MANIQA $\uparrow$                  & 0.283 & 0.272 & 0.372 & 0.221 & 0.273 & 0.326 & 0.236 & \textcolor{blue}{\textbf{0.379}} & \textcolor{red}{\textbf{0.393}} \\  
& DOVER $\uparrow$                   & 45.221 & 40.104 & 49.199 & 30.746 & 45.961 & 53.826 & 41.648 & \textcolor{blue}{\textbf{54.164}} & \textcolor{red}{\textbf{59.356}} \\  
& FastVQA $\uparrow$                 & 0.604 & 0.668 & 0.723 & 0.455 & 0.707 & \textcolor{blue}{\textbf{0.796}} & 0.651 & 0.788 & \textcolor{red}{\textbf{0.799}} \\ & \(E^{*}_\text{warp}\) $\downarrow$ & 2.458 & 2.399 & 2.292 & \textcolor{blue}{\textbf{1.177}} & 1.938 & \textcolor{red}{\textbf{1.168}} & 1.636 & 1.621 & 1.621 \\
\hline

\multirow{8}{*}{SPMCS}
& PSNR $\uparrow$                    & 22.578 & 22.918 & 23.039 & 22.331 & 21.598 & \textcolor{red}{\textbf{23.773}} & \textcolor{blue}{\textbf{23.495}} & 22.678 & 23.049 \\  
& LPIPS $\downarrow$                 & 0.473 & 0.391 & 0.371 & 0.595 & 0.367 & 0.325 & 0.346 & \textcolor{blue}{\textbf{0.324}} & \textcolor{red}{\textbf{0.312}} \\  
& A-FINE $\downarrow$                & 62.173 & 68.652 & 68.148 & 64.351 & \textcolor{blue}{\textbf{55.514}} & 56.869 & 61.093 & 61.286 & \textcolor{red}{\textbf{54.618}} \\
& MUSIQ $\uparrow$                   & 66.312 & 62.149 & 67.375 & 32.062 & 63.814 & \textcolor{blue}{\textbf{69.922}} & 55.173 & 69.915 & \textcolor{red}{\textbf{70.795}} \\  
& MANIQA $\uparrow$                  & 0.412 & 0.309 & 0.340 & 0.225 & 0.349 & 0.392 & 0.290 & \textcolor{red}{\textbf{0.422}} & \textcolor{blue}{\textbf{0.418}} \\ 
& DOVER $\uparrow$                   & 40.283 & 31.247 & 38.388 & 17.303 & \textcolor{red}{\textbf{46.400}} & 43.158 & 35.445 & \textcolor{blue}{\textbf{45.611}} & 45.341 \\  
& FastVQA $\uparrow$                 & 0.569 & 0.578 & \textcolor{blue}{\textbf{0.702}} & 0.283 & 0.690 & 0.676 & 0.575 & 0.692 & \textcolor{red}{\textbf{0.704}} \\  
& \(E^{*}_\text{warp}\) $\downarrow$ & 3.328 & 2.038 & 3.057 & 1.454 & 2.194 & \textcolor{red}{\textbf{1.022}} & 1.709 & \textcolor{blue}{\textbf{1.403}} & 1.426 \\ 
\hline

\multirow{8}{*}{RealVSR}
& PSNR $\uparrow$                    & 20.060 & 21.120 & 20.360 & 15.080 & 22.832 & \textcolor{red}{\textbf{23.393}} & \textcolor{blue}{\textbf{22.955}} & 20.465 & 21.184 \\ 
& LPIPS $\downarrow$                 & 0.263 & 0.219 & 0.242 & 0.409 & 0.196 & \textcolor{red}{\textbf{0.187}} & \textcolor{blue}{\textbf{0.193}} & 0.246 & 0.222 \\ 
& A-FINE $\downarrow$                & 36.214 & 31.285 & \textcolor{blue}{\textbf{29.439}} & 61.638 & 50.504 & 43.826 & 49.603 & 44.618 & \textcolor{red}{\textbf{25.857}} \\
& MUSIQ $\uparrow$                   & 67.714 & 70.734 & 70.908 & 67.947 & 64.101 & \textcolor{blue}{\textbf{70.949}} & 63.852 & 70.879 & \textcolor{red}{\textbf{74.008}} \\  
& MANIQA $\uparrow$                  & 0.414 & \textcolor{blue}{\textbf{0.484}} & 0.386 & 0.446 & 0.354 & 0.376 & 0.359 & 0.473 & \textcolor{red}{\textbf{0.503}} \\  
& DOVER $\uparrow$                   & 36.191 & 42.044 & \textcolor{red}{\textbf{54.048}} & 30.199 & 40.983 & 49.844 & 42.992 & 40.284 & \textcolor{blue}{\textbf{50.127}} \\  
& FastVQA $\uparrow$                 & 0.558 & 0.612 & 0.728 & 0.475 & 0.650 & \textcolor{blue}{\textbf{0.734}} & 0.625 & 0.628 & \textcolor{red}{\textbf{0.744}} \\ & \(E^{*}_\text{warp}\) $\downarrow$ & 4.175 & 4.119 & 4.148 & 6.393 & 2.348 & \textcolor{red}{\textbf{2.075}} & \textcolor{blue}{\textbf{2.343}} & 4.354 & 4.014 \\  
\hline

\multirow{5}{*}{VideoLQ}
& MUSIQ $\uparrow$                   & 57.489 & 53.092 & \textcolor{blue}{\textbf{63.901}} & 49.305 & 42.839 & 48.583 & 38.592 & 59.720 & \textcolor{red}{\textbf{67.133}} \\  
& MANIQA $\uparrow$                  & 0.327 & 0.247 & \textcolor{blue}{\textbf{0.343}} & 0.186 & 0.203 & 0.247 & 0.193 & 0.323 & \textcolor{red}{\textbf{0.431}} \\
& DOVER $\uparrow$                   & 36.778 & 31.938 & \textcolor{blue}{\textbf{41.093}} & 20.035 & 26.789 & 34.293 & 23.678 & 38.264 & \textcolor{red}{\textbf{45.871}} \\
& FastVQA $\uparrow$                 & 0.482 & 0.465 & \textcolor{blue}{\textbf{0.619}} & 0.392 & 0.429 & 0.553 & 0.369 & 0.597 & \textcolor{red}{\textbf{0.668}} \\  
& \(E^{*}_\text{warp}\) $\downarrow$ & 4.671 & 4.957 & 4.094 & \textcolor{red}{\textbf{2.074}} & 3.282 & 2.759 & \textcolor{blue}{\textbf{2.740}} & 3.888 & 3.552 \\
\hline

\end{tabular}
}
\vspace{-1mm}
\end{table*}

\begin{figure*}[t]
    \centering
    \includegraphics[width=0.95\textwidth]{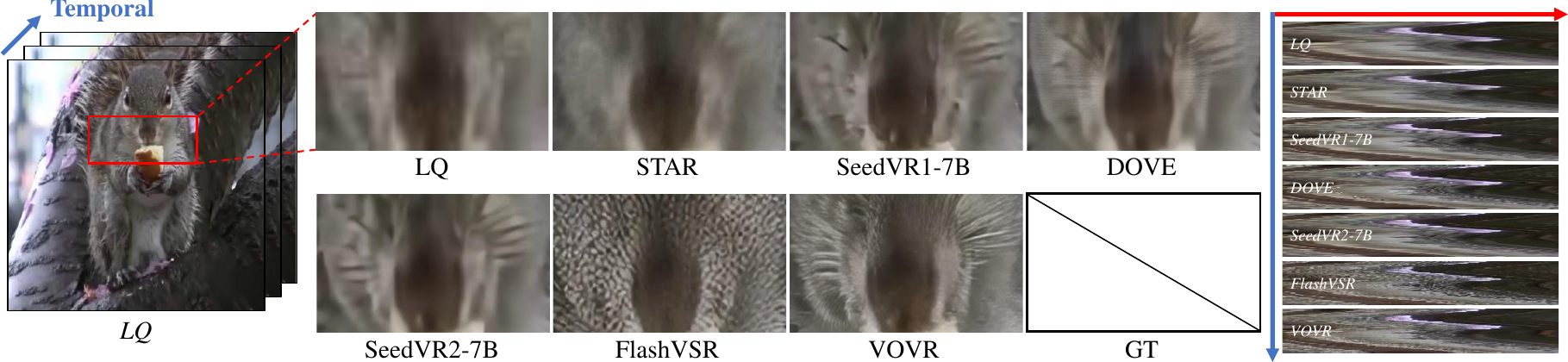}

    \vspace{2pt}

    \includegraphics[width=0.95\textwidth]{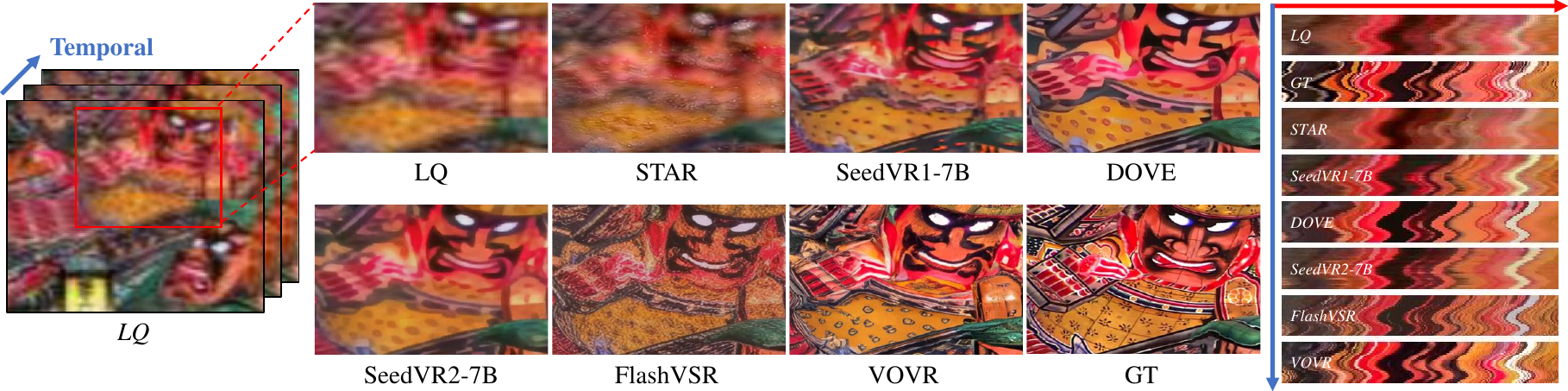}

    \vspace{2pt}

    \includegraphics[width=0.95\textwidth]{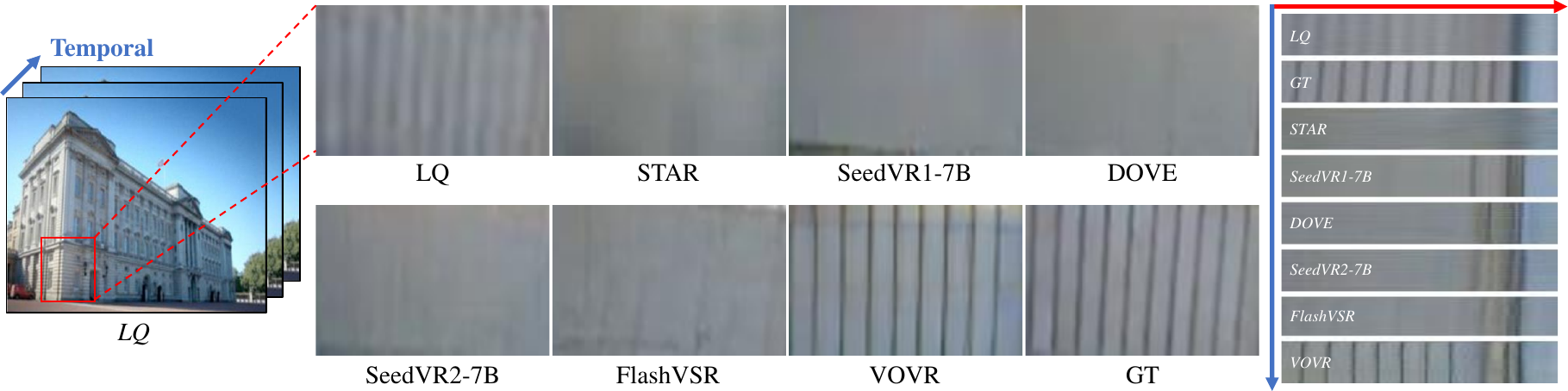}
\vspace{-2mm}
    \caption{\textbf{Qualitative comparison} on real-world and synthetic datasets. Left: spatial details on cropped regions. Right: temporal profiles along the red scanline; note that smooth stripes indicate stable temporal transitions.}
    \label{fig:comparison}
    \vspace{-3mm}
\end{figure*}

\noindent\textbf{Training Data.}
To learn the restoration priors, we build an image-video data pool from the web\footnotemark %
\footnotetext{\noindent
  {\fontfamily{ptm}\selectfont\urlstyle{same}%
   \url{https://www.unsplash.com/}\,;\;\url{https://www.pexels.com/}}} and public datasets~
\citep{li2024llava, an2026llava2, kirillov2023segment, ravi2024sam2, qiao2025vadb, xue2025ultravideo, wang2025spatialvid}. Following~\citep{wan2025wan, wu2026vosr}, we filter the  data  using image-entropy filtering, motion-richness filtering, and category-level de-duplication and balancing, resulting in over 90M images and 3M video clips (each clip contains more than 100 frames). We synthesize LQ-HQ training pairs with RealESRGAN degradation~\citep{wang2021realesrgan} for images and RealBasicVSR-like degradation~\citep{sun2025one} for videos.

\vspace{+1mm}
\noindent\textbf{Implementation Details.} 
We train VOVR purely from visual data, without relying on pretrained T2I and T2V diffusion backbones. 
VOVR has about 1.6B parameters in total, comprising a 0.13B bidirectional AE, a 1.4B DiT, and frozen condition extractors (DINOv2-B and Unimatch). The DiT consists of 30 transformer blocks, each comprising a self-attention layer, a cross-attention layer, and a gated feed-forward network, with 1536 hidden dimensions, 12 attention heads, and a feed-forward dimension of 8960. 
Following the curriculum in Sec.~\ref{sec:training}, we first train the AE to establish a stable video latent space and then train the DiT in the learned latent space. 
All models are trained using the PyTorch framework on 32 NVIDIA A800 GPUs. During inference, we use the distilled one-step model and process long videos with overlapping temporal chunks to fit GPU memory limits. 
More details of the network architecture, training configurations, and the training cost analysis are provided in the \textbf{Supplementary Material}.

\vspace{+1mm}
\noindent\textbf{Testing Datasets.} 
We evaluate our VOVR model on two synthetic benchmarks, UDM10~\citep{yi2019UDM10} (10 sequences) and SPMCS~\citep{tao2017SPMCS} (30 sequences), and two real-world benchmarks, RealVSR~\citep{yang2021realvsr} (50 sequences with paired HQ references) and VideoLQ~\citep{chan2022realbasicvsr} (50 sequences without ground truth). For UDM10 and SPMCS, we synthesize LQ-HQ pairs following the RealBasicVSR-like degradation pipeline in~\citep{sun2025one}, consistent with our training setup.

\vspace{+1mm}
\noindent\textbf{Compared Methods.} We compare VOVR with eight representative and state-of-the-art methods, including three T2I-based VR models (Upscale-A-Video (UAV)~\citep{zhou2024upscale}, MGLD~\citep{yang2024motion}, and DLoRAL~\citep{sun2025one}) and five T2V-based VR models (STAR~\citep{xie2025star}, SeedVR1-7B~\citep{wang2025seedvr}, DOVE~\citep{chen2025dove}, SeedVR2-7B~\citep{wang2025seedvr2}, and FlashVSR~\citep{zhuang2025flashvsr}).

\vspace{+1mm}
\noindent\textbf{Evaluation Metrics.} 
We report full-reference metrics (PSNR, LPIPS~\citep{zhang2018lpips}, {A-FINE~\citep{chen2025afine}}), no-reference image quality metrics (MUSIQ~\citep{ke2021musiq}, MANIQA~\citep{yang2022maniqa}), no-reference video quality metrics (DOVER~\citep{wu2023dover}, FastVQA~\citep{wu2022fastquality}), and the warping error $E^*_{warp}$~\citep{yang2024motion} for temporal consistency.

\begin{table*}[t]
\centering
\caption{{\textbf{Comparison between T2V-pretrained and our vision-only training settings}. Both settings use the same Wan2.1 DiT architecture, pretrained Wan2.1 VAE, training data, and optimization schedule. The best results are in \textbf{bold}.}}
\vspace{-2mm}
\label{tab:t2v_pretraining}
\setlength{\tabcolsep}{3pt}
\renewcommand{\arraystretch}{1.2}
\resizebox{0.85\linewidth}{!}{%
\begin{tabular}{|l||cc|ccccc|}
\hline
\multirow{2}{*}{Configuration}
& \multicolumn{2}{c|}{VideoLQ}
& \multicolumn{5}{c|}{RealVSR} \\
\cline{2-8}
& MUSIQ$\uparrow$ & DOVER$\uparrow$
& PSNR$\uparrow$ & SSIM$\uparrow$ & LPIPS$\downarrow$
& MUSIQ$\uparrow$ & DOVER$\uparrow$ \\
\hline
T2V-pretrained DiT + Text
& \textbf{64.80} & 36.16
& 19.06 & 0.548 & 0.290
& 73.80 & 37.37 \\

Randomly Initialized DiT + Vision-Only
& 63.44 & \textbf{36.64}
& \textbf{20.29} & \textbf{0.587} & \textbf{0.254}
& \textbf{74.01} & \textbf{39.90} \\
\hline
\end{tabular}%
}
\vspace{-2mm}
\end{table*}

\subsection{Experimental Results}

\noindent\textbf{Quantitative Comparison.} 
{We show the quantitative comparison on both synthetic and real-world video benchmarks in Tab.~\ref{tab:new_comparison}, from which several key observations can be made. First, VOVR shows strong performance on video-level assessment. It ranks first on FastVQA across all datasets and achieves the best DOVER on UDM10 and VideoLQ while remaining competitive on the other benchmarks. Second, VOVR offers a balance between perceptual quality and temporal consistency. It ranks first on MUSIQ across all four datasets, and ranks first on MANIQA on three of the four datasets, while ranking among the top three in $E^{*}_{\mathrm{warp}}$ on UDM10 (tied for third) and SPMCS. On RealVSR, it achieves a lower warping error than all T2I-based methods, alongside the best MUSIQ and MANIQA scores. Although several T2V-based methods attain lower warping errors, this metric can favor temporally smooth but less detailed outputs and should be considered together with perceptual quality. Third, although VOVR does not always lead on PSNR and LPIPS, it consistently achieves the best A-FINE on all three paired benchmarks. Unlike conventional full-reference metrics that treat the HQ reference as perfect and penalize content-consistent yet pixel-misaligned details (\eg, fur and hair), A-FINE retains an explicit fidelity term while adaptively balancing it against naturalness. The consistent lead of VOVR on A-FINE indicates that it can adhere to the input content while restoring natural details.}

\FloatBarrier
\begin{wrapfigure}{r}{3.28125in}
\vspace{-\intextsep}
\centering
\includegraphics[width=0.9\linewidth]{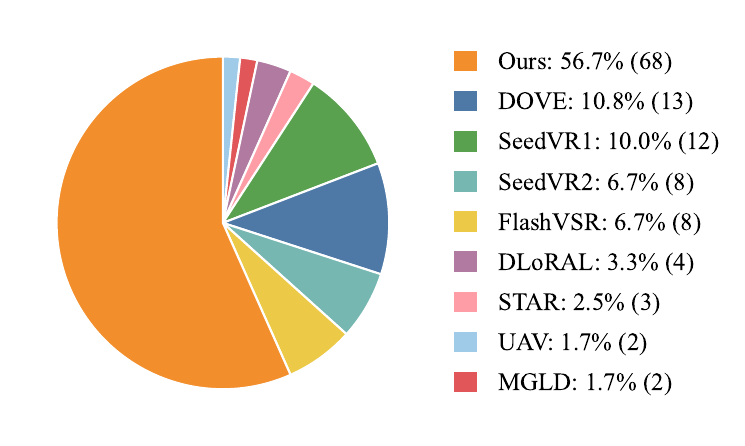}
\caption{{\textbf{User study results}. Ten participants evaluate 12 test cases, yielding 120 selections in total.}}
\label{fig:user_study}
\end{wrapfigure}
\noindent\textbf{Qualitative Comparison.} 
We visualize the VR results and temporal profiles of T2V-based methods in Fig.~\ref{fig:comparison}. Existing methods tend to over-smooth fine textures, distort local structures, or introduce visible artifacts. In contrast, VOVR restores clearer details while better preserving the underlying structures of the scene. For example, in the third case in Fig.~\ref{fig:comparison}, VOVR recovers the vertical building patterns with sharper yet more regular boundaries, whereas several competing methods either blur these structures or produce locally distorted textures. The temporal profiles further show that VOVR maintains stable transitions across frames while preserving fine details.
These observations are consistent with the quantitative results. More visual comparisons are provided in the \textbf{Supplementary Material}.

\vspace{+1mm}
\noindent\textbf{User Study.} 
We conduct a user study comparing all nine methods. Ten participants evaluate 12 test cases presented in randomized method order, selecting the best result based on perceptual quality, detail fidelity, and temporal consistency. As shown in {Fig.~\ref{fig:user_study}}, VOVR receives 68 of 120 selections (56.7\%), versus 13 (10.8\%) for the strongest competitor, indicating a clear preference for VOVR. More details are provided in the \textbf{Supplementary Material}.

\subsection{Ablation Study}
{We conduct ablations to verify the key designs of VOVR. For computational efficiency, all DiT-based variants follow the same reduced protocol by default: the DiT is trained on 13M images and 400K video clips sampled from the full training data (100K image iterations followed by 50K 5-frame video iterations), and evaluation also uses 5-frame clips.}

\begin{wraptable}[14]{r}{0.4999\textwidth}
\centering
\caption{\textbf{Reconstruction comparison} between the causal AE and bidirectional AE (\ie, BiAE) on clean videos. The two AEs share identical training data and settings. The best results are in \textbf{bold}.}

\label{tab:vae_reconstruction}
\setlength{\tabcolsep}{3pt}
\renewcommand{\arraystretch}{1.3}
\resizebox{0.92\linewidth}{!}{%
\begin{tabular}{|c|c||ccccc|}
\hline
Clip Length & AE & PSNR$\uparrow$ & SSIM$\uparrow$ & LPIPS$\downarrow$ & FID$\downarrow$ & $E_{\mathrm{warp}}^{*}$$\downarrow$ \\
\hline
\multirow{2}{*}{5}
& Causal & 32.16 & 0.924 & 0.042 & 9.01 & 3.4 \\
& BiAE  & \textbf{32.62} & \textbf{0.928} & \textbf{0.036} & \textbf{8.33} & \textbf{3.0} \\
\hline
\multirow{2}{*}{9}
& Causal & 32.32 & 0.926 & 0.042 & 7.97 & 3.2 \\
& BiAE  & \textbf{32.81} & \textbf{0.931} & \textbf{0.037} & \textbf{7.74} & \textbf{3.0} \\
\hline
\multirow{2}{*}{21}
& Causal & 33.09 & 0.933 & 0.038 & 5.56 & 2.9 \\
& BiAE  & \textbf{33.72} & \textbf{0.939} & \textbf{0.034} & \textbf{5.30} & \textbf{2.8} \\
\hline
\end{tabular}%
\vspace{-2mm}
}
\end{wraptable}

\noindent\textbf{Effectiveness of Vision-Only Configuration.}
{We compare two paradigms to build a restoration model: adapting a T2V-pretrained DiT with its text conditioning retained, and training a randomly initialized DiT directly with visual conditions $z^{\mathrm{LQ}}$, $c_{\mathrm{sem}}$, and $c_{\mathrm{mot}}$. Both paradigms use the same Wan2.1 DiT architecture, pretrained Wan2.1 VAE, restoration training data, and optimization schedule, while the T2V-pretrained one additionally benefits from extensive T2V pretraining.}

\noindent{As shown in Tab.~\ref{tab:t2v_pretraining}, both settings achieve comparable MUSIQ, while the vision-only variant attains better DOVER on both datasets and higher fidelity on RealVSR (\eg, PSNR 19.06$\rightarrow$20.29 dB, LPIPS 0.290$\rightarrow$0.254). These results suggest that learning restoration directly with visual conditions is an effective alternative to adapting a T2V backbone.}

\vspace{+1mm}
\noindent{\textbf{Effectiveness of the Bidirectional AE.}}
{We compare AE reconstruction on clean HQ videos under identical training data and optimization settings, varying only the causality of temporal convolutions and chunk-wise processing. Evaluation covers 9 static LSDIR~\citep{li2023lsdir} scenes repeated temporally, 40 mild-motion clips from RealBSR~\citep{wei2023realbsr} and YouHQ~\citep{zhou2024upscale}, and 12 clips with the largest motion magnitudes from REDS~\citep{nah2019REDS} and UDM10~\citep{yi2019UDM10}. As shown in Tab.~\ref{tab:vae_reconstruction}, the bidirectional AE improves fidelity, perceptual quality, and temporal consistency at all tested clip lengths, demonstrating the benefit of past and future context. At 21 frames, PSNR increases (33.09$\rightarrow$33.72\,dB), SSIM increases (0.933$\rightarrow$0.939)  and $E_{\mathrm{warp}}^{*}$ decreases (2.9$\rightarrow$2.8), showing reconstruction gains persist over longer temporal windows.}

\begin{wraptable}{r}{0.52\textwidth}
\centering
\caption{{\textbf{Ablation study on key components of VOVR}, evaluated on VideoLQ under the reduced 5-frame protocol.  ``Full Configuration'' uses the bidirectional AE, $c_{\mathrm{sem}}$ (temporally averaged), and $c_{\mathrm{mot}}$. The last row replaces temporal averaging with concatenation for $c_{\mathrm{sem}}$. The best results are in \textbf{bold}.}}
\label{tab:ablation}

\setlength{\tabcolsep}{3pt}
\renewcommand{\arraystretch}{1.3}
\resizebox{\linewidth}{!}{
\begin{tabular}{|l||c|c|c|c|}
\hline
Configuration 
& MUSIQ $\uparrow$ 
& DOVER $\uparrow$ 
& FastVQA $\uparrow$ 
& \(E^{*}_{\mathrm{warp}}\) $\downarrow$ \\
\hline
Full Configuration 
& 60.53 & 38.25 & 	\textbf{0.529} & 4.4 \\
w/ Causal AE 
& 55.51 & 32.72 & 	0.479  & 4.3 \\
w/o Semantic Tokens \(c_{\mathrm{sem}}\) 
& 60.43 & 33.88 & 0.509 & 4.4 \\
w/o Motion Tokens \(c_{\mathrm{mot}}\) 
& 60.23 & \textbf{38.42} & 	0.521  & 4.8 \\
w/ Concatenated \(c_{\mathrm{sem}}\) 
& \textbf{60.78} & 38.24 & 0.525 & \textbf{4.2} \\
\hline
\end{tabular}
}

\end{wraptable}

\noindent{\textbf{Effectiveness of Key Components.}} 
{Tab.~\ref{tab:ablation} presents an ablation study of the key components of VOVR. Both the AE and the DiT are trained from scratch, with the DiT following the reduced training protocol as described above.}

\vspace{+0.5mm}
\noindent{\textit{{Bidirectional AE.}}}
Replacing the bidirectional AE with a causal one clearly degrades all quality metrics (\eg, DOVER 38.25$\rightarrow$32.72) with comparable $E^{*}_{\mathrm{warp}}$. Together with the reconstruction results in Tab.~\ref{tab:vae_reconstruction}, it shows bidirectional temporal modeling yields more faithful latents that benefit restoration.

\vspace{+0.5mm}
\noindent\textit{Restoration-Oriented Conditioning.}
Removing $c_{\mathrm{sem}}$ degrades video-level quality (DOVER 38.25$\rightarrow$33.88), while removing $c_{\mathrm{mot}}$ worsens temporal consistency ($E^{*}_{\mathrm{warp}}$ 4.4$\rightarrow$4.8). Concatenating per-chunk $c_{\mathrm{sem}}$ performs on par with temporal averaging, but its token length grows linearly with video duration; we thus adopt the compact averaging. More ablations are in the \textbf{Supplementary Material}.

\section{Conclusion}
\label{sec:limit}

We proposed VOVR, an effective vision-only framework for video restoration. It learns spatial and temporal generative priors directly from visual data, without relying on pretrained T2I/T2V diffusion backbones. We first developed a bidirectional AE that captures both past and future frames to reduce latent ambiguity and improve fine-detail reconstruction. We then developed a restoration-oriented DiT conditioned on visual semantics and explicit motion cues extracted from the LQ input, anchoring the generation to the degraded video. Experiments show that VOVR achieves strong video quality using one-step inference, with visual comparisons demonstrating rich spatial details and temporal coherence. These results support the conclusion that learning restoration-oriented generative priors directly from visual data is an effective approach to video restoration. 

\vspace{+1.5mm}
\noindent\textbf{Limitations.} Despite its strong performance, VOVR has some limitations. First, optical flow estimated from heavily degraded LQ videos may be inaccurate, propagating errors into the motion condition. Second, the spatial and temporal compression of the AE may sacrifice fine-scale structures (\eg, small text). Pixel-space diffusion \cite{li2025jit, sun2026pixrestore}, which  models restoration in pixel space, offers a promising direction to address these challenges.

\clearpage
\normalsize
\newcommand{\VOVRCombined}{}
\setcounter{section}{0}
\setcounter{equation}{0}
\setcounter{footnote}{0}
\renewcommand{\theHsection}{supp.\arabic{section}}
\renewcommand{\theHequation}{supp.\arabic{equation}}
\renewcommand{\theHfigure}{supp.\arabic{figure}}
\renewcommand{\theHtable}{supp.\arabic{table}}
\newcommand{\maketitlesupplementary}{%
  \begin{center}{\LARGE\bfseries Supplementary Material}\end{center}}
\let\originalfigure\figure
\renewcommand{\figure}[1][]{\originalfigure[p]}
\AddToHook{env/subfigure/begin}{\setlength{\linewidth}{0.84\linewidth}}

\clearpage
\ifdefined\VOVRCombined\else\setcounter{page}{1}\fi
\maketitlesupplementary\setcounter{figure}{0}
\setcounter{table}{0}
\renewcommand{\thefigure}{S\arabic{figure}}
\renewcommand{\thetable}{S\arabic{table}}

\noindent This supplementary file provides the following materials:

\begin{itemize}
\item {\textbf{Training details and cost} (referring to Introduction, Section~3.3, and Section~4.1 in the main paper).}
\item \textbf{More ablation studies} (referring to Section~3.2, Section~3.3 and Section~4.3 in the main paper).

\item \textbf{More details and analysis of the user study} (referring to Section~4.2 in the main paper).
\item \textbf{Comparison of the complexity of different methods}.
\item \textbf{More real-world visual comparisons} (referring to Section~4.2 in the main paper).

\end{itemize}

\section{Training Details and Cost}
\label{sec:training_cost}
\label{sec:training_details}

Both AE and DiT are trained from scratch in a progressive manner, transitioning from images to videos and from short to long temporal clips. During multi-step model training, we adopt a \emph{mixed image-video training strategy}: each batch consists of $N$-frame video clips or videos simulated by $N$ frames of repeated images, which is widely adopted in prior works~\citep{sun2025one, wan2025wan} to strengthen spatial detail synthesis while enabling temporal modeling. We empirically set the image-video mixing ratio to 50\%, which provides a good balance between spatial quality and temporal modeling capability.

\vspace{+1mm}
\noindent\textbf{AE Training.}
We train the bidirectional AE from scratch at $256\times256$ resolution in three stages: (1) 2D image training for 320K steps with batch size 480; (2) inflation to a 3D bidirectional AE and training on 9-frame clips and repeated images for 50K steps with batch size 32; (3) fine-tuning for 90K steps with batch size 16 on clips and repeated images, lengths of which are uniformly sampled from $\{5,9,13,17,21\}$. All batch sizes are global. All stages use $\mathcal{L}_1+\mathcal{L}_{\mathrm{LPIPS}}$, Adam with $(\beta_1,\beta_2)=(0.9,0.999)$, a constant learning rate of $1.0\times10^{-4}$, no weight decay, gradient clipping at 1.0, and bf16 precision. The latent dimension is 16, with $8\times$ spatial and $4\times$ temporal downsampling.

\vspace{+1mm}
\noindent\textbf{DiT Training.}
With the bidirectional AE frozen, we train the DiT from scratch using the curriculum in Tab.~\ref{tab:training_recipe}: (1) single-image training at $256\times256$ for 200K steps with batch size 256; (2) mixed image-video training with 5-frame clips at $512\times512$ for 100K steps and batch size 32 to learn high-resolution details and video dynamics; (3) fine-tuning on high-quality data with 9-frame clips at $512\times512$ for 100K steps and batch size 32; (4) further fine-tuning with 21-frame clips at $512\times512$ for 100K steps with batch size 32 for long-range temporal modeling. 
Motion conditioning is enabled throughout the training, with zero motion tokens for single images and repeated-image clips. The DiT uses a hidden dimension of 1536, 30 blocks, 12 attention heads, and a patch size of $(1,2,2)$.

\vspace{+1mm}
\noindent\textbf{One-Step Distillation.}
After obtaining the converged multi-step model, we adapt it into a one-step generator. We train for 4K steps with a global batch size of 16 on 21-frame clips at $512\times512$ (Tab.~\ref{tab:training_recipe}). The multi-step model's EMA checkpoint serves only to initialize the generator, which predicts the clean latent in one step:
$\hat z_0 = z_1-v_\theta(z_1,t=1,z^{\mathrm{LQ}},c_{\mathrm{sem}},c_{\mathrm{mot}})$.
The generator objective is:
\begin{equation}
    \mathcal{L}_{G}
    =
    \mathcal{L}_{1}
    +\mathcal{L}_{\mathrm{DISTS}}
    +\mathcal{L}_{\mathrm{GAN}}^{2D}
    +\mathcal{L}_{\mathrm{GAN}}^{3D},
\end{equation}
with all loss weights set to $1.0$. Following~\cite{wu2025omgsr}, both discriminators in $\mathcal{L}_{\mathrm{GAN}}^{2D}$ and $\mathcal{L}_{\mathrm{GAN}}^{3D}$ use binary cross-entropy losses with real and fake labels of $0.8$ and $0$, respectively.

\vspace{+2mm}
\begingroup
\noindent\textbf{Training Cost of VOVR.}
We quantify training volume using the number of input pixels processed in training:
\begin{equation}
    C = \sum_{s=1}^{S} N_s \times B_s \times H_s \times W_s \times F_s,
    \label{eq:training_cost}
\end{equation}
where $S$ is the number of training stages, and $N_s$, $B_s$, $H_s \times W_s$, and $F_s$ denote the number of iterations, global batch size, spatial resolution, and the number of frames per sample in stage $s$, respectively. For variable-length training, we use the expected frame count; repeated images are counted according to the number of input frames.

For the AE, the three stages consume approximately 10.07\,T, 0.94\,T, and 1.23\,T pixels, respectively, totaling 12.24\,T pixels. The third-stage estimate uses the expected clip length of 13 frames under uniform sampling from $\{5,9,13,17,21\}$.
For the DiT, the four stages consume approximately 3.36\,T, 4.19\,T, 7.55\,T, and 17.62\,T pixels, respectively. One-step generator training adds approximately 0.35\,T pixels; together, 33.1\,T pixels are consumed for the DiT and one-step generator.
Overall, VOVR requires about \textbf{45.3\,T training pixels}. 
Our progressive recipe supports training a native restoration model from scratch at a manageable training scale, with each stage specified above.
\par
\endgroup

\begin{table*}[t]
  \centering
  \caption{\textbf{Training recipe for VOVR}. PT denotes pretraining, SFT denotes supervised fine-tuning, LR denotes learning rate, and EMA denotes exponential moving average.}
  \label{tab:training_recipe}
  \small
  \setlength{\tabcolsep}{3pt}
  \renewcommand{\arraystretch}{1.0} 
  \begin{tabular}{l cccc c}
    \toprule
    & \multicolumn{4}{c}{Multi-step DiT} & Distill to \\
    \cmidrule(lr){2-5}
    & PT $1\!\times\!256_{px}$ & PT $5\!\times\!512_{px}$ & SFT $9\!\times\!512_{px}$ & SFT $21\!\times\!512_{px}$ & One-step \\
    \midrule
    Learning rate   & $1.0\!\times\!10^{-4}$   & $1.0\!\times\!10^{-4}$   & $1.0\!\times\!10^{-4}$   & $1.0\!\times\!10^{-4}$   & $1.0\!\times\!10^{-4}$ \\
    LR scheduler    & Constant   & Constant   & Constant   & Constant   & Constant \\
    Warm-up steps   & 0          & 0          & 0          & 0          & 0 \\
    Training steps  & 200K       & 100K       & 100K       & 100K       & 4K \\
    Global batch size & 256      & 32         & 32         & 32         & 16 \\
    Weight decay    & 0.01       & 0.01       & 0.01       & 0.01       & 0.01 \\
    Gradient clip   & 1.0        & 1.0        & 1.0        & 1.0        & 1.0 \\
    EMA             & 0.9999     & 0.9999     & 0.9999     & 0.9999     & 0.999 \\
    Optimizer       & \multicolumn{5}{c}{AdamW ($\beta_1 = 0.9$, $\beta_2 = 0.95$)} \\
\bottomrule
\end{tabular}
\end{table*}

\vspace{+2mm}
\begingroup
\noindent\textbf{Training Cost of Representative T2I/T2V-based Methods.}
We summarize the training volume of two representative T2I and T2V-based VR methods, DLoRAL~\citep{sun2025one} and SeedVR1~\citep{wang2025seedvr}, including VAE training, U-Net/DiT pretraining and restoration fine-tuning. Note that these calculations are based on the disclosed configurations of these methods, serving as a reference for the training scale of VOVR relative to methods adapted from pretrained T2I/T2V backbones.
\par
\endgroup

\vspace{+1mm}
\noindent\textbf{\textit{DLoRAL.}}
DLoRAL~\citep{sun2025one} inherits the SD~2.1 VAE \citep{rombach2022high}. The initial VAE training runs for approximately 247K iterations, with the batch size and resolution not fully disclosed. The public model card reports two subsequent fine-tuning runs of approximately 313K and 280K iterations, both with batch size 192\footnotemark%
\footnotetext{\noindent
  {\fontfamily{ptm}\selectfont\urlstyle{same}%
   \url{https://huggingface.co/stabilityai/sd-vae-ft-mse}}}.
Assuming a resolution of 256$\times$256, these runs consume approximately 3.94\,T and 3.52\,T pixels, respectively, and produce alternative VAE variants. 
For U-Net pretraining, the SD~2.1 model card documents 550K iterations at 256$\times$256, 850K at 512$\times$512, and a further 220K at 512$\times$512, all with batch size 2048\footnotemark%
\footnotetext{\noindent
  {\fontfamily{ptm}\selectfont\urlstyle{same}%
   \url{https://huggingface.co/stabilityai/stable-diffusion-2-1}}}.
These stages total approximately 648\,T pixels.
For restoration fine-tuning, DLoRAL uses 4 A100 GPUs, batch size 16, and 3-frame inputs at 512$\times$512. About 100K iterations are used, yielding an estimated usage of 1.3\,T pixels. 
Overall, DLoRAL involves an unknown initial VAE training volume plus 3.94\,T or 3.52\,T pixels for VAE fine-tuning, depending on the variant, approximately 648\,T pixels for U-Net pretraining, and an estimated 1.3\,T pixels for restoration fine-tuning. 

\vspace{+1mm}
\noindent\textbf{\textit{SeedVR1.}}
SeedVR1~\citep{wang2025seedvr} trains its VAE from scratch for 115K iterations with a global batch size of 160 and 17-frame inputs at 256$\times$256, totaling 20.50\,T pixels.
This value is calculated directly from the reported configuration.
For DiT pretraining, SeedVR1 initializes its video diffusion model from SD3-Medium~\citep{esser2024sd3}. The disclosed SD3 low-resolution stage accounts for 134\,T pixels, while the complete pretraining volume is unavailable.
For restoration fine-tuning, SeedVR1 reports 30K H100 GPU-hours on 256 GPUs with approximately 150 720p frames per batch per GPU. Assuming 15\,s per iteration gives approximately 28K iterations and an estimated training volume of 1{,}000\,T pixels. 
Overall, SeedVR1 involves approximately 20.50\,T pixels for VAE training, 134\,T pixels for the disclosed low-resolution stage of DiT pretraining, and an estimated 1{,}000\,T pixels for restoration fine-tuning. 

\section{Ablation Study}
\label{sec:ablation}

We provide additional ablations to verify the effectiveness of visual conditioning and the distillation design. Specifically, we compare visual and text conditioning with a randomly initialized DiT, and analyze the adversarial objectives as well as the training data used for one-step distillation. Unless otherwise specified, these studies follow the reduced 5-frame protocol in Section~4.3 of the main paper.

\begin{wraptable}{r}{0.49\textwidth}
\centering

\caption{\textbf{Visual versus text conditioning} with a randomly initialized DiT. All variants use the same randomly initialized Wan2.1 DiT, pretrained Wan2.1 VAE, training data, and optimization schedule. Results are evaluated on VideoLQ. The best results are in \textbf{bold}.}
\label{tab:conditioning_fixed_vae}
\setlength{\tabcolsep}{5pt}
\renewcommand{\arraystretch}{1.4}
\resizebox{0.76\linewidth}{!}{
\begin{tabular}{|l||c|c|}
\hline
Condition & MUSIQ $\uparrow$ & DOVER $\uparrow$ \\
\hline
$z^{\mathrm{LQ}}$ + Text
& 55.54 & 26.59 \\
$z^{\mathrm{LQ}}$ + Text + $c_{\mathrm{mot}}$
& 57.94 & 28.01 \\
$z^{\mathrm{LQ}}$ + $c_{\mathrm{mot}}$
& 57.95 & 26.02 \\
$z^{\mathrm{LQ}}$ + $c_{\mathrm{sem}}$ + $c_{\mathrm{mot}}$
& \textbf{63.44} & \textbf{36.64} \\
\hline
\end{tabular}
}

\end{wraptable}


\vspace{+2mm}

\noindent\textbf{Effectiveness of Visual Conditioning.}
In the main paper, we have ablated the individual contributions of $c_{\mathrm{sem}}$ and $c_{\mathrm{mot}}$ (Tab.~4 in the main paper) and compared our vision-only setting with a T2V-pretrained, text-conditioned counterpart (Tab.~2 in the main paper). The latter comparison favors the T2V-based counterpart, as it additionally benefits from large-scale T2V pretraining. To more directly examine the contribution of visual conditioning, we further compare visual and text conditioning under the same random initialization setting. All variants use the same randomly initialized Wan2.1 DiT, pretrained Wan2.1 VAE, training data, and optimization schedule; only the conditioning signals differ. The text condition is extracted from the first LQ frame using a fixed lightweight degradation-aware tagger~\citep{wu2024seesr}. As shown in Tab.~\ref{tab:conditioning_fixed_vae}, adding $c_{\mathrm{mot}}$ to the text-conditioned baseline improves both metrics (MUSIQ 55.54$\rightarrow$57.94, DOVER 26.59$\rightarrow$28.01), confirming the benefit of explicit motion cues. Given the same $z^{\mathrm{LQ}}+c_{\mathrm{mot}}$, adding text improves DOVER (26.02$\rightarrow$28.01), while adding $c_{\mathrm{sem}}$ yields larger gains on both metrics (MUSIQ 57.95$\rightarrow$63.44, DOVER 26.02$\rightarrow$36.64). With motion conditioning held fixed, replacing text with $c_{\mathrm{sem}}$ improves MUSIQ (57.94$\rightarrow$63.44) and DOVER (28.01$\rightarrow$36.64). These results indicate that $c_{\mathrm{sem}}$ acts as an effective semantic condition for the DiT trained from scratch.

\vspace{+2mm}
\noindent\textbf{Effectiveness of the Distillation Design.}
In addition to the above studies, this ablation is conducted at full scale: all one-step variants are initialized from the same full-scale multi-step model. Inspired by~\citep{wu2025omgsr}, we adopt reconstruction and perceptual objectives together with adversarial supervision, and extend this framework to VR with video-level adversarial learning. As shown in Tab.~\ref{tab:distill_ablation}, distillation using only the reconstruction and perceptual objectives, \ie, $\mathcal{L}_{1}+\mathcal{L}_{\mathrm{DISTS}}$, improves PSNR on RealVSR but substantially reduces perceptual and video quality relative to the multi-step model. Adding the video-level adversarial objective $\mathcal{L}_{\mathrm{GAN}}^{3D}$ improves the one-step model.
On VideoLQ, all the three quality metrics are improved by large margins (\eg, DOVER 30.98$\rightarrow$46.19).
Consistent gains are observed on RealVSR (\eg, MUSIQ 60.55$\rightarrow$70.78).
The results show that video-level adversarial supervision improves overall quality over reconstruction and perceptual objectives alone during one-step distillation.

\suppressfloats[t]
\begin{table}[t]
\centering
\caption{
\textbf{Ablation study of the one-step distillation strategy}.
All one-step variants are initialized from the same full-scale multi-step model and distilled for the same number of iterations. The best results are in \textbf{bold}.
}
\label{tab:distill_ablation}
\setlength{\tabcolsep}{3pt}
\renewcommand{\arraystretch}{2.05}
\resizebox{1.0\linewidth}{!}{
\begin{tabular}{|l||cccc|cccccc|}
\hline
\multirow{2}{*}{Configuration}
& \multicolumn{4}{c|}{VideoLQ}
& \multicolumn{6}{c|}{RealVSR} \\
\cline{2-11}
& MUSIQ$\uparrow$
& DOVER$\uparrow$
& FastVQA$\uparrow$
& $E_{\mathrm{warp}}^*\downarrow$
& PSNR$\uparrow$
& LPIPS$\downarrow$
& MUSIQ$\uparrow$
& DOVER$\uparrow$
& FastVQA$\uparrow$
& $E_{\mathrm{warp}}^*\downarrow$ \\
\hline
Multi-step Model & 59.75 & 39.30 & 0.589 & 3.674 & 22.44 & \textbf{0.197} & 72.13 & 45.76 & 0.677 & 4.690 \\
$\mathcal{L}_1+\mathcal{L}_{\text{DISTS}}$ & 44.54 & 30.98 & 0.490 & 3.654 & \textbf{23.64} & 0.274 & 60.55 & 40.77 & 0.639 & 4.707 \\
$+\mathcal{L}^{3D}_{\text{GAN}}$ & 65.68 & 46.19 & 0.668 & 3.634 & 20.72 & 0.283 & 70.78 & 46.07 & 0.735 & 4.603 \\
$+\mathcal{L}^{2D}_{\text{GAN}}+\mathcal{L}^{3D}_{\text{GAN}}$ & \textbf{67.37} & \textbf{47.66} & \textbf{0.676} & \textbf{3.513} & 20.79 & 0.248 & \textbf{74.34} & \textbf{50.91} & 0.735 & 4.394 \\
$+\mathcal{L}^{2D}_{\text{GAN}}+\mathcal{L}^{3D}_{\text{GAN}}$ (pure video) & 67.13 & 45.87 & 0.668 & 3.552 & 21.18 & 0.222 & 74.01 & 50.13 & \textbf{0.744} & \textbf{4.014} \\
\hline
\end{tabular}
}
\end{table}

We further complement the video-level discriminator with the frame-level adversarial objective $\mathcal{L}_{\mathrm{GAN}}^{2D}$.
Combining the 2D and 3D adversarial objectives further improves perceptual and video quality over using the 3D objective alone.
On RealVSR, MUSIQ and DOVER increase (\eg, DOVER 46.07$\rightarrow$50.91), while FastVQA remains unchanged at 0.735.
Similar improvements are observed on VideoLQ (\eg, DOVER 46.19$\rightarrow$47.66).
While the video-level objective supervises clip-level appearance and dynamics, the additional frame-level objective provides more direct supervision for local textures and structures. The accompanying decrease in warping errors on both datasets suggests that these spatial quality gains are achieved without compromising temporal consistency.

\smallskip
Finally, replacing the mixed image-video distillation data inherited from the SFT stage with pure video data improves fidelity and temporal consistency on RealVSR.
Specifically, metrics such as PSNR (20.79$\rightarrow$21.18), LPIPS (0.248$\rightarrow$0.222), FastVQA (0.735$\rightarrow$0.744) and $E_{\mathrm{warp}}^*$ (4.394$\rightarrow$4.014) are improved. These gains come with only slight decreases in MUSIQ (74.34$\rightarrow$74.01) and DOVER (50.91$\rightarrow$50.13) on RealVSR, and moderate decreases of DOVER (47.66$\rightarrow$45.87) on VideoLQ.
We adopt the pure video data setting with both 2D and 3D adversarial objectives for the final one-step model.

\section{User Study Details}
\label{sec:supp_user_study}

To further evaluate VOVR from a human perception perspective, we conduct a user study using 12 LQ video clips drawn from our evaluation benchmarks and Wikimedia\footnote{\noindent{\fontfamily{ptm}\selectfont\urlstyle{same}\url{https://commons.wikimedia.org/}}}, as shown in Fig.~\ref{fig:user_study_cases}. The clips range in length from 30 frames (UDM10) to 300 frames (real-world LQ videos from Wikimedia), allowing participants to assess both spatial details and temporal consistency.

\begingroup
\linespread{1.06}\selectfont
\noindent\begin{minipage}{\linewidth}
    \captionsetup{type=figure,skip=5pt,font=small}
    \captionsetup[subfigure]{skip=4pt,font=small}
    \edef\panelwidth{\the\dimexpr0.485\linewidth\relax}
    \centering
    \begin{subfigure}[b]{\panelwidth}
        \centering
        \includegraphics[width=\textwidth]{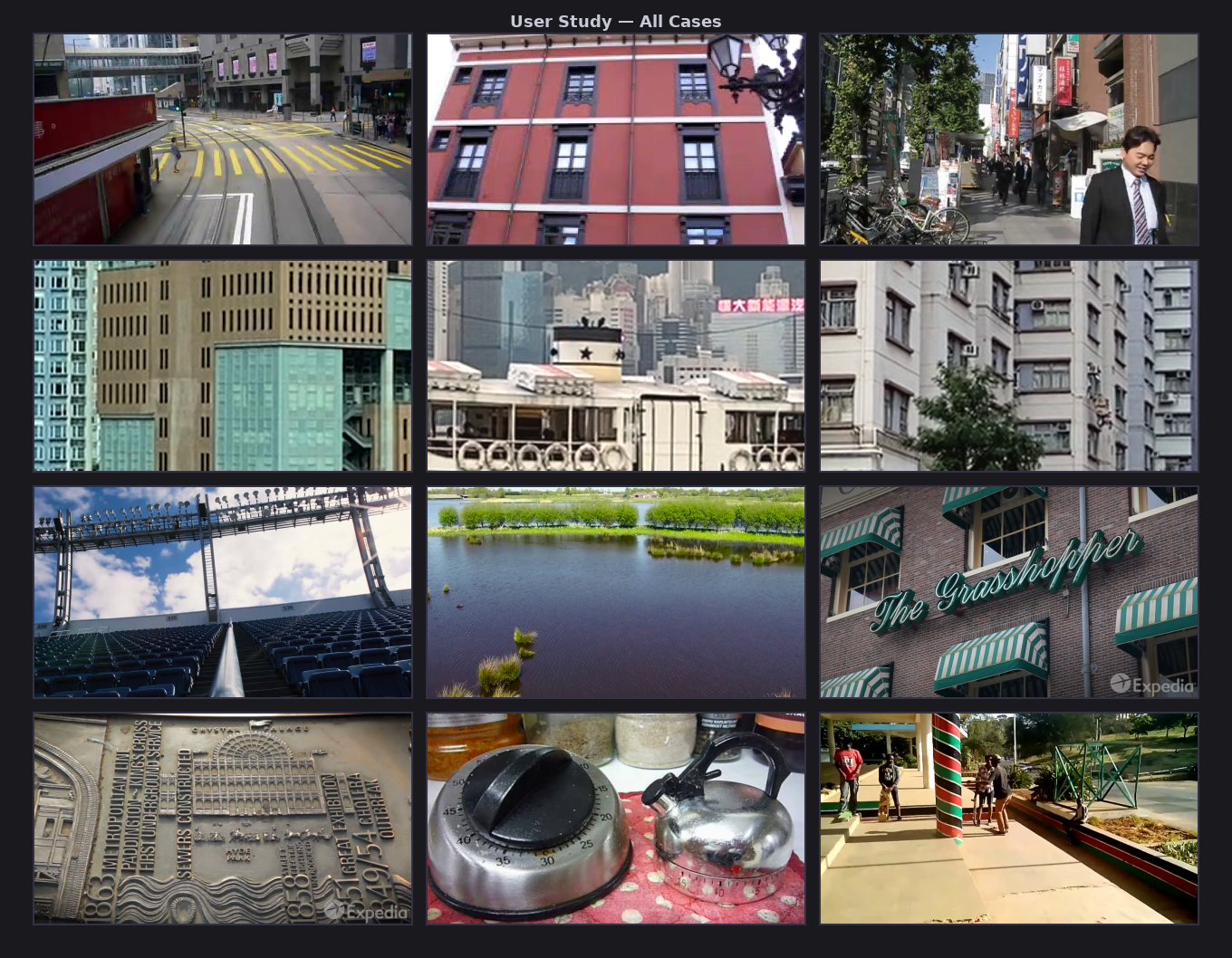}
        \caption{Thumbnail montage of the videos used in the study.}
        \label{fig:user_study_cases}
    \end{subfigure}
    \hfill
    \begin{subfigure}[b]{\panelwidth}
        \centering
        \includegraphics[width=\textwidth]{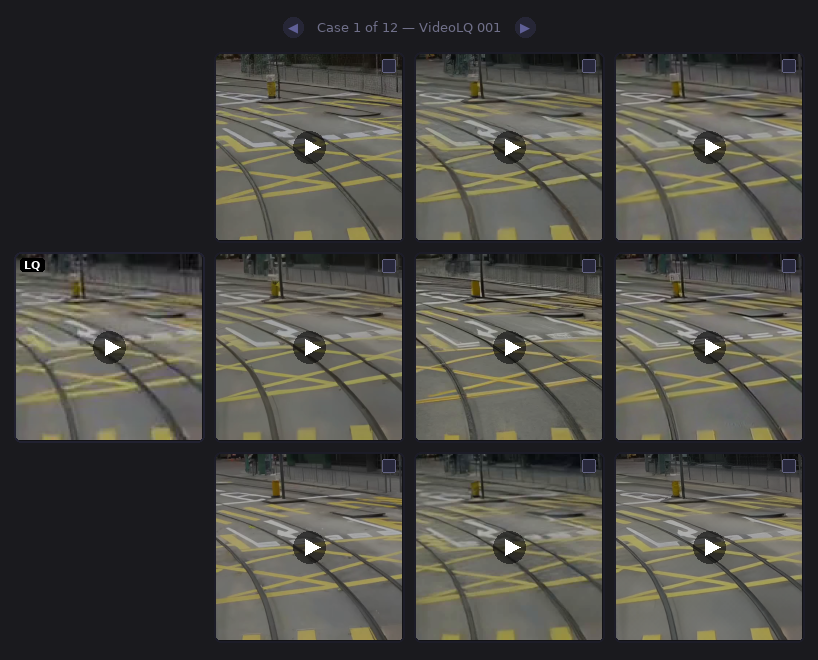}
        \caption{Video comparison interface.}
        \label{fig:user_study_comparison}
    \end{subfigure}
    \caption{{\textbf{User study settings}. (a) Thumbnail montage of the used 12 videos, drawn from VideoLQ (first row), RealVSR (second row), UDM10 and SPMCS (next four cases), and real-world LQ videos downloaded from Wikimedia (last two cases). (b) Video comparison interface, where playing any video starts synchronized playback of all videos. The LQ input video is placed on the left column of the screen. Participants select their most preferred result using the checkbox at the upper-right corner of each video.}}
    \label{fig:user_study_interface}
\end{minipage}\par\vspace{12pt}

\noindent For each case, participants view the LQ input alongside the restored results from all compared methods and select their preferred result. They are instructed to prioritize temporal consistency and consider detail clarity and fidelity to the LQ input when results exhibit similar temporal consistency. As shown in Fig.~\ref{fig:user_study_comparison}, the interface supports synchronized video playback, and participants indicate their choice using the corresponding checkbox.

\noindent Each participant makes one selection per case, yielding 120 votes in total. As shown in Fig.~5 of the main paper, VOVR receives the most votes (68/120, 56.7\%), followed by the strongest competing method with 13/120 votes (10.8\%). This preference is consistent with VOVR's balance of temporal coherence and spatial detail observed in the qualitative comparisons. During synchronized playback, persistent flickering and frame-to-frame texture variations become more apparent, reducing the appealing-ness of T2I-based methods such as DLoRAL \cite{sun2025one} despite their sharp individual frames. Although T2V-based methods \citep{wang2025seedvr, chen2025dove, zhuang2025flashvsr} generally provide better temporal coherence, VOVR further offers clearer textures and better-preserved structures, leading to the most appealing VR performance aligning with human perception.

\vspace{+2mm}
\noindent\textbf{Ethical Considerations.}
All ten participants voluntarily participated in the user study after being explicitly informed that their evaluation results would be used for academic research and publication. Informed consent was obtained from all participants prior to the study.
\par\endgroup

\par\newpage
\begin{table}[!t]
\centering
\caption{\textbf{Complexity comparison among different methods}. All methods are evaluated using 50 $2048 \times 2048$ frames for the VR task. Inference time is measured on an A100 GPU and includes the entire pipeline: data loading, processing, and result storage.}
\label{tab:complexity_comparison}
\setlength{\tabcolsep}{3pt} 
\renewcommand{\arraystretch}{1.2} 
\resizebox{0.85\textwidth}{!}{
\begin{tabular}{|c||c|c|c|c|c|c|c|c|c|}
\hline
& UAV & MGLD & DLoRAL & STAR & DOVE & SeedVR1 & SeedVR2 & FlashVSR & \textbf{Ours} \\ \hline
Inference Step & 30 & 50 & 1 & 15 & 1 & 50 & 1 & 1 & 1 \\ \hline
Inference Time (s/50 frames) & 3640 & 4146 & 346 & 2830 & 338 & 37206 & 304 & \textbf{222} & 294 \\ \hline
\# Total Param (M) & 14442 & 1430 & \textbf{1300} & 2492 & 10549 & 8240 & 8240 & 1780 & 1628 \\ \hline
\end{tabular}
}
\end{table}
\setlength{\textfloatsep}{10pt plus 1pt minus 2pt}
\titlespacing*{\section}{0pt}{8pt}{5pt}
\noindent\begin{minipage}{\linewidth}
    \captionsetup{type=figure,skip=5pt}
    \centering
    \includegraphics[width=0.95\textwidth, trim=0 27pt 0 10pt, clip]{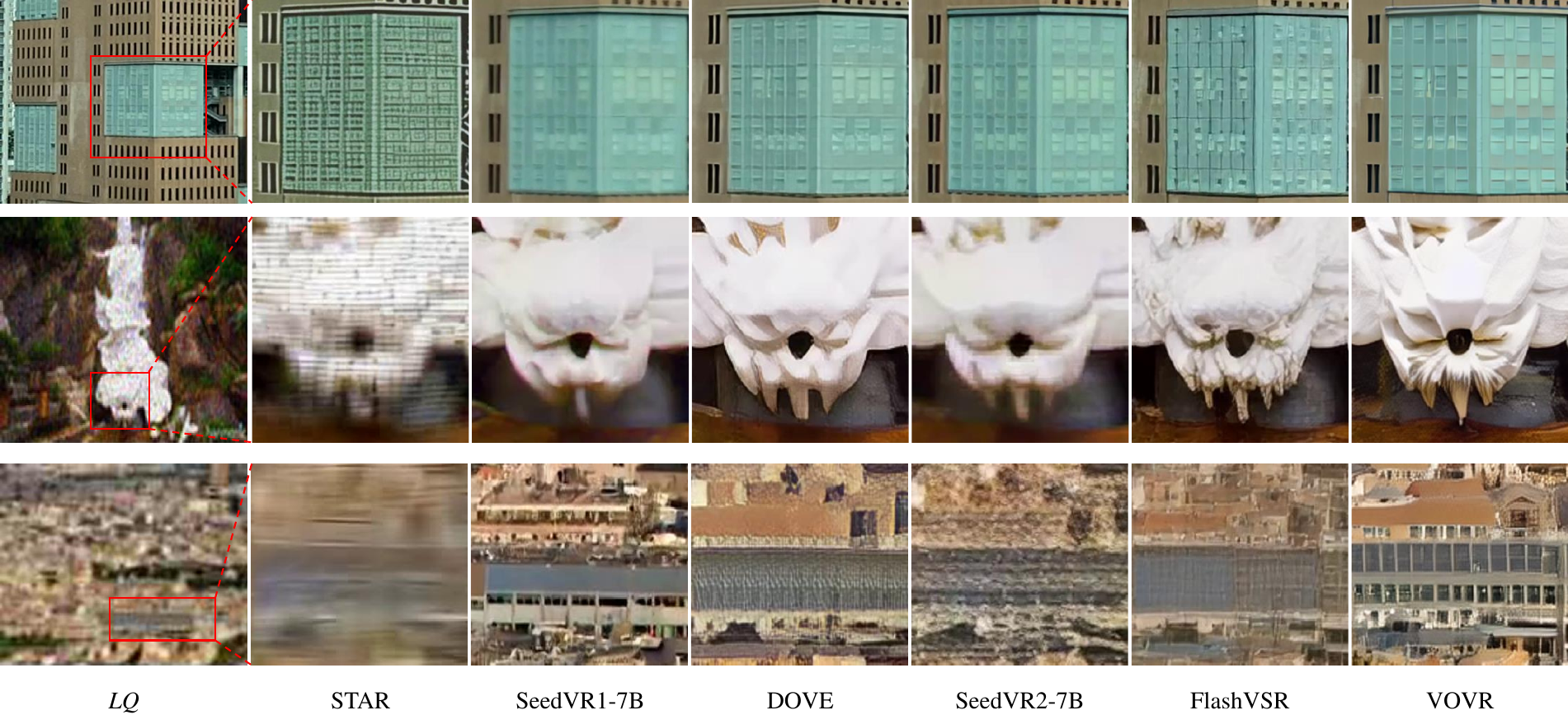}
    \par\vspace{2pt}
    \includegraphics[width=0.95\textwidth]{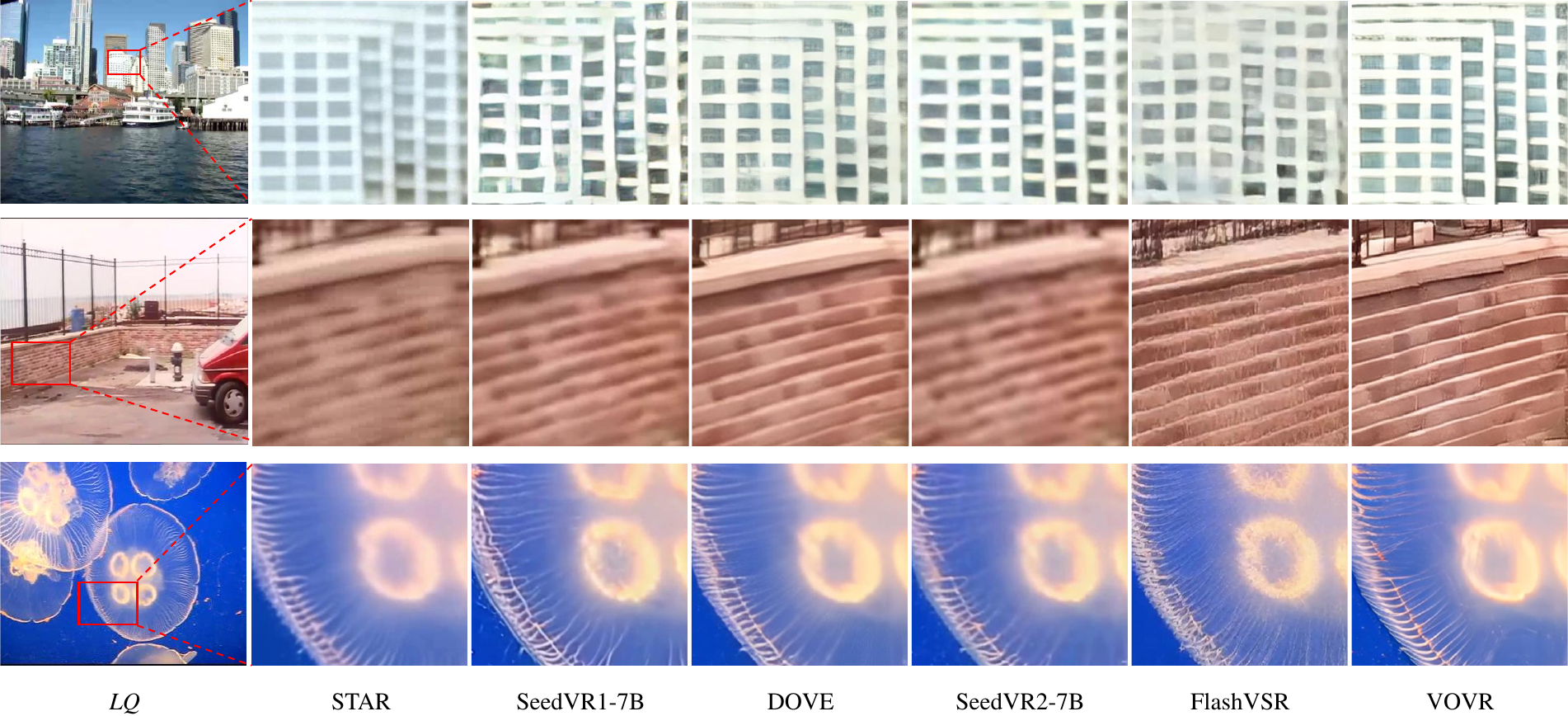}
    \caption{\textbf{More qualitative comparisons} with T2V-based methods on videos from UDM10, SPMCS, RealVSR, and VideoLQ. VOVR produces richer spatial details and more realistic textures while preserving temporal coherence.}
    \label{fig:supp_visual}
\end{minipage}\par

\vspace{+2mm}
\section{Complexity Comparison}

\label{sec:complexity}

In Tab.~\ref{tab:complexity_comparison}, we compare the inference efficiency and model size of all competing methods. Multi-step methods such as Upscale-A-Video (\textit{i.e.,} UAV) (30 steps), MGLD (50 steps), STAR (15 steps), and SeedVR1 (50 steps) incur substantially higher inference latency, ranging from 2,830s to over 37,000s for 50 frames, which entails significant computational overhead. VOVR has comparable model size and inference speed to DLoRAL (1,300M, 346s) and FlashVSR (1,780M, 222s), with 1,628M parameters and 294s per 50 frames, while delivering superior restoration quality as shown in Tab.~1 of the main paper.

\vspace{+2mm}
\section{More Visual Comparisons}
\label{sec:more_visual}

Fig.~\ref{fig:supp_visual} presents additional qualitative comparisons on UDM10, SPMCS, RealVSR, and VideoLQ. Across diverse scenes and degradation types, VOVR produces more natural textures and better preserves scene structures, yielding visually coherent results with fewer local distortions than competing T2V-based methods.

\FloatBarrier

\clearpage




\small
\begin{thebibliography}{62}
\providecommand{\natexlab}[1]{#1}
\providecommand{\url}[1]{\texttt{#1}}
\expandafter\ifx\csname urlstyle\endcsname\relax
  \providecommand{\doi}[1]{doi: #1}\else
  \providecommand{\doi}{doi: \begingroup \urlstyle{rm}\Url}\fi

\bibitem[An et~al.(2026)An, Xie, Tang, Yan, Tan, Zhu, Chen, Zhao, Qin, Yang, Shen, Zhang, Zhang, Zhang, Cheng, Zhang, Wu, Ge, Ran, Song, Li, Feng, Hu, Chen, Niu, Li, Feng, Liu, Ge, and Deng]{an2026llava2}
Xiang An, Yin Xie, Feilong Tang, Yunyao Yan, Huajie Tan, Didi Zhu, Changrui Chen, Xiuwei Zhao, Bin Qin, Kaicheng Yang, Yifei Shen, Yuanhan Zhang, Kaichen Zhang, Wenkang Zhang, Zheng Cheng, Nansen Zhang, Chunsheng Wu, Chunjiang Ge, Zimin Ran, Dehua Song, Chunyuan Li, Shikun Feng, Ming Hu, Zhangquan Chen, Junbo Niu, Bo Li, Ziyong Feng, Ziwei Liu, Zongyuan Ge, and Jiankang Deng.
\newblock Llava-onevision-2: Towards next-generation perceptual intelligence, 2026.

\bibitem[Bulat and Tzimiropoulos(2018)]{bulat2018superfan}
Adrian Bulat and Georgios Tzimiropoulos.
\newblock Super-fan: Integrated facial landmark localization and super-resolution of real-world low resolution faces in arbitrary poses with gans.
\newblock In \emph{Proceedings of the IEEE conference on computer vision and pattern recognition}, pages 109--117, 2018.

\bibitem[Bulat et~al.(2018)Bulat, Yang, and Tzimiropoulos]{bulat2018learnagan}
Adrian Bulat, Jing Yang, and Georgios Tzimiropoulos.
\newblock To learn image super-resolution, use a gan to learn how to do image degradation first.
\newblock In \emph{Proceedings of the European conference on computer vision (ECCV)}, pages 185--200, 2018.

\bibitem[Cao et~al.(2021)Cao, Li, Zhang, and Van~Gool]{cao2021vrt}
Jiezhang Cao, Yawei Li, Kai Zhang, and Luc Van~Gool.
\newblock Video super-resolution transformer.
\newblock \emph{arXiv preprint arXiv:2106.06847}, 2021.

\bibitem[Chan et~al.(2021)Chan, Wang, Yu, Dong, and Loy]{chan2021basicvsr}
Kelvin~CK Chan, Xintao Wang, Ke Yu, Chao Dong, and Chen~Change Loy.
\newblock Basicvsr: The search for essential components in video super-resolution and beyond.
\newblock In \emph{Proceedings of the IEEE/CVF conference on computer vision and pattern recognition}, pages 4947--4956, 2021.

\bibitem[Chan et~al.(2022{\natexlab{a}})Chan, Zhou, Xu, and Loy]{chan2022basicvsr++}
Kelvin~CK Chan, Shangchen Zhou, Xiangyu Xu, and Chen~Change Loy.
\newblock Basicvsr++: Improving video super-resolution with enhanced propagation and alignment.
\newblock In \emph{Proceedings of the IEEE/CVF conference on computer vision and pattern recognition}, pages 5972--5981, 2022{\natexlab{a}}.

\bibitem[Chan et~al.(2022{\natexlab{b}})Chan, Zhou, Xu, and Loy]{chan2022realbasicvsr}
Kelvin~CK Chan, Shangchen Zhou, Xiangyu Xu, and Chen~Change Loy.
\newblock Investigating tradeoffs in real-world video super-resolution.
\newblock In \emph{Proceedings of the IEEE/CVF Conference on Computer Vision and Pattern Recognition}, pages 5962--5971, 2022{\natexlab{b}}.

\bibitem[Chen et~al.(2025{\natexlab{a}})Chen, Wu, Ma, and Zhang]{chen2025afine}
Du Chen, Tianhe Wu, Kede Ma, and Lei Zhang.
\newblock Toward generalized image quality assessment: Relaxing the perfect reference quality assumption.
\newblock In \emph{Proceedings of the 2025 IEEE/CVF Computer Vision and Pattern Recognition Conference}, pages 12742--12752, 2025{\natexlab{a}}.

\bibitem[Chen et~al.(2026)Chen, Dong, Sun, Yang, and Pan]{chen_STCDiT}
Junyang Chen, Jiangxin Dong, Long Sun, Yixin Yang, and Jinshan Pan.
\newblock Stcdit: Spatio-temporally consistent diffusion transformer for high-quality video super-resolution.
\newblock In \emph{CVPR}, 2026.

\bibitem[Chen et~al.(2025{\natexlab{b}})Chen, Zou, Zhang, Su, Yuan, Guo, and Zhang]{chen2025dove}
Zheng Chen, Zichen Zou, Kewei Zhang, Xiongfei Su, Xin Yuan, Yong Guo, and Yulun Zhang.
\newblock Dove: Efficient one-step diffusion model for real-world video super-resolution.
\newblock \emph{arXiv preprint arXiv:2505.16239}, 2025{\natexlab{b}}.

\bibitem[Esser et~al.(2024)Esser, Kulal, Blattmann, Entezari, M{\"u}ller, Saini, Levi, Lorber, Sauer, Boesel, et~al.]{esser2024sd3}
Patrick Esser, Sumith Kulal, Andreas Blattmann, Rahim Entezari, Jonas M{\"u}ller, Harry Saini, Yam Levi, Dominik Lorber, Axel Sauer, Frederic Boesel, et~al.
\newblock Scaling rectified flow transformers for high-resolution image synthesis.
\newblock \emph{arXiv preprint arXiv:2403.03206}, 2024.

\bibitem[Fuoli et~al.(2019)Fuoli, Gu, and Timofte]{fuoli2019duf}
Dario Fuoli, Shuhang Gu, and Radu Timofte.
\newblock Efficient video super-resolution through recurrent latent space propagation.
\newblock In \emph{2019 IEEE/CVF International Conference on Computer Vision Workshop (ICCVW)}, pages 3476--3485. IEEE, 2019.

\bibitem[Ho and Salimans(2022)]{Ho2022ClassifierFreeDG}
Jonathan Ho and Tim Salimans.
\newblock Classifier-free diffusion guidance.
\newblock \emph{ArXiv}, abs/2207.12598, 2022.

\bibitem[Hu et~al.(2022)Hu, Shen, Wallis, Allen-Zhu, Li, Wang, Wang, and Chen]{hu2022lora}
Edward~J. Hu, Yelong Shen, Phillip Wallis, Zeyuan Allen-Zhu, Yuanzhi Li, Shean Wang, Lu Wang, and Weizhu Chen.
\newblock {LoRA}: Low-rank adaptation of large language models.
\newblock In \emph{International Conference on Learning Representations}, 2022.

\bibitem[Ke et~al.(2021)Ke, Wang, Wang, Milanfar, and Yang]{ke2021musiq}
Junjie Ke, Qifei Wang, Yilin Wang, Peyman Milanfar, and Feng Yang.
\newblock Musiq: Multi-scale image quality transformer.
\newblock In \emph{Proceedings of the IEEE/CVF international conference on computer vision}, pages 5148--5157, 2021.

\bibitem[Kirillov et~al.(2023)Kirillov, Mintun, Ravi, Mao, Rolland, Gustafson, Xiao, Whitehead, Berg, Lo, et~al.]{kirillov2023segment}
Alexander Kirillov, Eric Mintun, Nikhila Ravi, Hanzi Mao, Chloe Rolland, Laura Gustafson, Tete Xiao, Spencer Whitehead, Alexander~C Berg, Wan-Yen Lo, et~al.
\newblock Segment anything.
\newblock In \emph{Proceedings of the IEEE/CVF international conference on computer vision}, pages 4015--4026, 2023.

\bibitem[Ledig et~al.(2017)Ledig, Theis, Husz{\'a}r, Caballero, Cunningham, Acosta, Aitken, Tejani, Totz, Wang, et~al.]{ledig2017photo}
Christian Ledig, Lucas Theis, Ferenc Husz{\'a}r, Jose Caballero, Andrew Cunningham, Alejandro Acosta, Andrew Aitken, Alykhan Tejani, Johannes Totz, Zehan Wang, et~al.
\newblock Photo-realistic single image super-resolution using a generative adversarial network.
\newblock In \emph{Proceedings of the IEEE conference on computer vision and pattern recognition}, pages 4681--4690, 2017.

\bibitem[Li et~al.(2024)Li, Zhang, Guo, Zhang, Li, Zhang, Zhang, Zhang, Li, Liu, et~al.]{li2024llava}
Bo Li, Yuanhan Zhang, Dong Guo, Renrui Zhang, Feng Li, Hao Zhang, Kaichen Zhang, Peiyuan Zhang, Yanwei Li, Ziwei Liu, et~al.
\newblock Llava-onevision: Easy visual task transfer.
\newblock \emph{arXiv preprint arXiv:2408.03326}, 2024.

\bibitem[Li et~al.(2022)Li, Yang, Chang, Chen, Feng, Xu, Li, and Chen]{li2022srdiff}
Haoying Li, Yifan Yang, Meng Chang, Shiqi Chen, Huajun Feng, Zhihai Xu, Qi Li, and Yueting Chen.
\newblock Srdiff: Single image super-resolution with diffusion probabilistic models.
\newblock \emph{Neurocomputing}, 479:\penalty0 47--59, 2022.

\bibitem[Li and He(2025)]{li2025jit}
Tianhong Li and Kaiming He.
\newblock Back to basics: Let denoising generative models denoise.
\newblock \emph{arXiv preprint arXiv:2511.13720}, 2025.

\bibitem[Li et~al.(2020)Li, Tao, Guo, Qi, Lu, and Jia]{li2020mucan}
Wenbo Li, Xin Tao, Taian Guo, Lu Qi, Jiangbo Lu, and Jiaya Jia.
\newblock Mucan: Multi-correspondence aggregation network for video super-resolution.
\newblock In \emph{Computer Vision--ECCV 2020: 16th European Conference, Glasgow, UK, August 23--28, 2020, Proceedings, Part X 16}, pages 335--351. Springer, 2020.

\bibitem[Li et~al.(2023)Li, Zhang, Liang, Cao, Liu, Gong, Zhang, Tang, Liu, Demandolx, et~al.]{li2023lsdir}
Yawei Li, Kai Zhang, Jingyun Liang, Jiezhang Cao, Ce Liu, Rui Gong, Yulun Zhang, Hao Tang, Yun Liu, Denis Demandolx, et~al.
\newblock Lsdir: A large scale dataset for image restoration.
\newblock In \emph{Proceedings of the IEEE/CVF Conference on Computer Vision and Pattern Recognition}, pages 1775--1787, 2023.

\bibitem[Liu et~al.(2022{\natexlab{a}})Liu, Yang, Fu, and Qian]{liu2022learning}
Chengxu Liu, Huan Yang, Jianlong Fu, and Xueming Qian.
\newblock Learning trajectory-aware transformer for video super-resolution.
\newblock In \emph{Proceedings of the IEEE/CVF conference on computer vision and pattern recognition}, pages 5687--5696, 2022{\natexlab{a}}.

\bibitem[Liu et~al.(2022{\natexlab{b}})Liu, Gong, and Liu]{liu2022flow}
Xingchao Liu, Chengyue Gong, and Qiang Liu.
\newblock Flow straight and fast: Learning to generate and transfer data with rectified flow.
\newblock \emph{arXiv preprint arXiv:2209.03003}, 2022{\natexlab{b}}.

\bibitem[Menon et~al.(2020)Menon, Damian, Hu, Ravi, and Rudin]{menon2020pulse}
Sachit Menon, Alexandru Damian, Shijia Hu, Nikhil Ravi, and Cynthia Rudin.
\newblock Pulse: Self-supervised photo upsampling via latent space exploration of generative models.
\newblock In \emph{Proceedings of the ieee/cvf conference on computer vision and pattern recognition}, pages 2437--2445, 2020.

\bibitem[Mur-Labadia et~al.(2026)Mur-Labadia, Muckley, Bar, Assran, Sinha, Rabbat, LeCun, Ballas, and Bardes]{murlabadia2026vjepa2_1}
Lorenzo Mur-Labadia, Matthew Muckley, Amir Bar, Mahmoud Assran, Koustuv Sinha, Michael Rabbat, Yann LeCun, Nicolas Ballas, and Adrien Bardes.
\newblock V-jepa 2.1: Unlocking dense features in video self-supervised learning.
\newblock \emph{arXiv preprint arXiv:2603.14482}, 2026.

\bibitem[Nah et~al.(2019)Nah, Baik, Hong, Moon, Son, Timofte, and Mu~Lee]{nah2019REDS}
Seungjun Nah, Sungyong Baik, Seokil Hong, Gyeongsik Moon, Sanghyun Son, Radu Timofte, and Kyoung Mu~Lee.
\newblock Ntire 2019 challenge on video deblurring and super-resolution: Dataset and study.
\newblock In \emph{Proceedings of the IEEE/CVF conference on computer vision and pattern recognition workshops}, pages 0--0, 2019.

\bibitem[Oquab et~al.(2023)Oquab, Darcet, Moutakanni, Vo, Szafraniec, Khalidov, Fernandez, Haziza, Massa, El-Nouby, Howes, Huang, Xu, Sharma, Li, Galuba, Rabbat, Assran, Ballas, Synnaeve, Misra, Jegou, Mairal, Labatut, Joulin, and Bojanowski]{oquab2023dinov2}
Maxime Oquab, Timothée Darcet, Theo Moutakanni, Huy~V. Vo, Marc Szafraniec, Vasil Khalidov, Pierre Fernandez, Daniel Haziza, Francisco Massa, Alaaeldin El-Nouby, Russell Howes, Po-Yao Huang, Hu Xu, Vasu Sharma, Shang-Wen Li, Wojciech Galuba, Mike Rabbat, Mido Assran, Nicolas Ballas, Gabriel Synnaeve, Ishan Misra, Herve Jegou, Julien Mairal, Patrick Labatut, Armand Joulin, and Piotr Bojanowski.
\newblock {DINOv2}: Learning robust visual features without supervision.
\newblock \emph{arXiv preprint arXiv:2304.07193}, 2023.

\bibitem[Qiao et~al.(2025)Qiao, Zheng, Bo, Peng, Huang, Jiang, Wang, Chen, Zhou, and Jin]{qiao2025vadb}
Qianqian Qiao, DanDan Zheng, Yihang Bo, Bao Peng, Heng Huang, Longteng Jiang, Huaye Wang, Jingdong Chen, Jun Zhou, and Xin Jin.
\newblock Vadb: A large-scale video aesthetic database with professional and multi-dimensional annotations.
\newblock \emph{arXiv preprint arXiv:2510.25238}, 2025.

\bibitem[Ravi et~al.(2024)Ravi, Gabeur, Hu, Hu, Ryali, Ma, Khedr, R{\"a}dle, Rolland, Gustafson, Mintun, Pan, Alwala, Carion, Wu, Girshick, Doll{\'a}r, and Feichtenhofer]{ravi2024sam2}
Nikhila Ravi, Valentin Gabeur, Yuan-Ting Hu, Ronghang Hu, Chaitanya Ryali, Tengyu Ma, Haitham Khedr, Roman R{\"a}dle, Chloe Rolland, Laura Gustafson, Eric Mintun, Junting Pan, Kalyan~Vasudev Alwala, Nicolas Carion, Chao-Yuan Wu, Ross Girshick, Piotr Doll{\'a}r, and Christoph Feichtenhofer.
\newblock Sam 2: Segment anything in images and videos.
\newblock \emph{arXiv preprint arXiv:2408.00714}, 2024.

\bibitem[Rombach et~al.(2022)Rombach, Blattmann, Lorenz, Esser, and Ommer]{rombach2022high}
Robin Rombach, Andreas Blattmann, Dominik Lorenz, Patrick Esser, and Bj{\"o}rn Ommer.
\newblock High-resolution image synthesis with latent diffusion models.
\newblock In \emph{Proceedings of the IEEE/CVF conference on computer vision and pattern recognition}, pages 10684--10695, 2022.

\bibitem[Saharia et~al.(2022)Saharia, Ho, Chan, Salimans, Fleet, and Norouzi]{sr3}
Chitwan Saharia, Jonathan Ho, William Chan, Tim Salimans, David~J Fleet, and Mohammad Norouzi.
\newblock Image super-resolution via iterative refinement.
\newblock \emph{IEEE Transactions on Pattern Analysis and Machine Intelligence}, 45\penalty0 (4):\penalty0 4713--4726, 2022.

\bibitem[Sim{\'e}oni et~al.(2025)Sim{\'e}oni, Vo, Seitzer, Baldassarre, Oquab, Jose, Khalidov, Szafraniec, Yi, Ramamonjisoa, Massa, Haziza, Wehrstedt, Wang, Darcet, Moutakanni, Sentana, Roberts, Vedaldi, Tolan, Brandt, Couprie, Mairal, J{\'e}gou, Labatut, and Bojanowski]{simeoni2025dinov3}
Oriane Sim{\'e}oni, Huy~V. Vo, Maximilian Seitzer, Federico Baldassarre, Maxime Oquab, Cijo Jose, Vasil Khalidov, Marc Szafraniec, Seungeun Yi, Micha{\"e}l Ramamonjisoa, Francisco Massa, Daniel Haziza, Luca Wehrstedt, Jianyuan Wang, Timoth{\'e}e Darcet, Th{\'e}o Moutakanni, Leonel Sentana, Claire Roberts, Andrea Vedaldi, Jamie Tolan, John Brandt, Camille Couprie, Julien Mairal, Herv{\'e} J{\'e}gou, Patrick Labatut, and Piotr Bojanowski.
\newblock {DINOv3}, 2025.

\bibitem[Sun et~al.(2026)Sun, Wu, Kong, Zhao, Yi, Sun, Liu, Zhang, and Zhang]{sun2026pixrestore}
Lingchen Sun, Rongyuan Wu, Xiangtao Kong, Jixin Zhao, Qiaosi Yi, Yujing Sun, Shuaizheng Liu, Zhengqiang Zhang, and Lei Zhang.
\newblock Pixrestore: Unified image restoration via pixel diffusion transformer.
\newblock \emph{arXiv preprint arXiv: https://arxiv.org/pdf/2608.16793}, 2026.

\bibitem[Sun et~al.(2025)Sun, Sun, Liu, Wu, Zhang, and Zhang]{sun2025one}
Yujing Sun, Lingchen Sun, Shuaizheng Liu, Rongyuan Wu, Zhengqiang Zhang, and Lei Zhang.
\newblock One-step diffusion for detail-rich and temporally consistent video super-resolution.
\newblock In \emph{The Thirty-ninth Annual Conference on Neural Information Processing Systems}, 2025.

\bibitem[Tao et~al.(2017)Tao, Gao, Liao, Wang, and Jia]{tao2017SPMCS}
Xin Tao, Hongyun Gao, Renjie Liao, Jue Wang, and Jiaya Jia.
\newblock Detail-revealing deep video super-resolution.
\newblock In \emph{Proceedings of the IEEE international conference on computer vision}, pages 4472--4480, 2017.

\bibitem[Wan et~al.(2025)Wan, Wang, Ai, Wen, Mao, Xie, Chen, Yu, Zhao, Yang, et~al.]{wan2025wan}
Team Wan, Ang Wang, Baole Ai, Bin Wen, Chaojie Mao, Chen-Wei Xie, Di Chen, Feiwu Yu, Haiming Zhao, Jianxiao Yang, et~al.
\newblock Wan: Open and advanced large-scale video generative models.
\newblock \emph{arXiv preprint arXiv:2503.20314}, 2025.

\bibitem[Wang et~al.(2025{\natexlab{a}})Wang, Lin, Lin, Ren, Wei, Yue, Zhou, Chen, Zhao, Yang, et~al.]{wang2025seedvr2}
Jianyi Wang, Shanchuan Lin, Zhijie Lin, Yuxi Ren, Meng Wei, Zongsheng Yue, Shangchen Zhou, Hao Chen, Yang Zhao, Ceyuan Yang, et~al.
\newblock Seedvr2: One-step video restoration via diffusion adversarial post-training.
\newblock \emph{arXiv preprint arXiv:2506.05301}, 2025{\natexlab{a}}.

\bibitem[Wang et~al.(2025{\natexlab{b}})Wang, Lin, Wei, Zhao, Yang, Xiao, Loy, and Jiang]{wang2025seedvr}
Jianyi Wang, Zhijie Lin, Meng Wei, Yang Zhao, Ceyuan Yang, Fei Xiao, Chen~Change Loy, and Lu Jiang.
\newblock Seedvr: Seeding infinity in diffusion transformer towards generic video restoration.
\newblock \emph{arXiv preprint arXiv:2501.01320}, 2025{\natexlab{b}}.

\bibitem[Wang et~al.(2025{\natexlab{c}})Wang, Yuan, Zheng, Lin, Gao, Chen, Bao, Zhang, Zeng, Zhou, et~al.]{wang2025spatialvid}
Jiahao Wang, Yufeng Yuan, Rujie Zheng, Youtian Lin, Jian Gao, Lin-Zhuo Chen, Yajie Bao, Yi Zhang, Chang Zeng, Yanxi Zhou, et~al.
\newblock Spatialvid: A large-scale video dataset with spatial annotations.
\newblock \emph{arXiv preprint arXiv:2509.09676}, 2025{\natexlab{c}}.

\bibitem[Wang et~al.(2019)Wang, Chan, Yu, Dong, and Change~Loy]{wang2019edvr}
Xintao Wang, Kelvin~CK Chan, Ke Yu, Chao Dong, and Chen Change~Loy.
\newblock Edvr: Video restoration with enhanced deformable convolutional networks.
\newblock In \emph{Proceedings of the IEEE/CVF conference on computer vision and pattern recognition workshops}, pages 0--0, 2019.

\bibitem[Wang et~al.(2021)Wang, Xie, Dong, and Shan]{wang2021realesrgan}
Xintao Wang, Liangbin Xie, Chao Dong, and Ying Shan.
\newblock Real-esrgan: Training real-world blind super-resolution with pure synthetic data.
\newblock In \emph{Proceedings of the IEEE/CVF international conference on computer vision}, pages 1905--1914, 2021.

\bibitem[Wang et~al.(2023)Wang, Yang, Chen, Wang, Guo, Chau, Liu, Qiao, Kot, and Wen]{wang2023sinsr}
Yufei Wang, Wenhan Yang, Xinyuan Chen, Yaohui Wang, Lanqing Guo, Lap-Pui Chau, Ziwei Liu, Yu Qiao, Alex~C Kot, and Bihan Wen.
\newblock Sinsr: Diffusion-based image super-resolution in a single step.
\newblock \emph{arXiv preprint arXiv:2311.14760}, 2023.

\bibitem[Wei et~al.(2023)Wei, Sun, Guo, Liu, Li, Chen, Ji, and Lin]{wei2023realbsr}
Pengxu Wei, Yujing Sun, Xingbei Guo, Chang Liu, Guanbin Li, Jie Chen, Xiangyang Ji, and Liang Lin.
\newblock Towards real-world burst image super-resolution: Benchmark and method.
\newblock In \emph{Proceedings of the IEEE/CVF International Conference on Computer Vision}, pages 13233--13242, 2023.

\bibitem[Wu et~al.(2022)Wu, Chen, Hou, Liao, Wang, Sun, Yan, and Lin]{wu2022fastquality}
Haoning Wu, Chaofeng Chen, Jingwen Hou, Liang Liao, Annan Wang, Wenxiu Sun, Qiong Yan, and Weisi Lin.
\newblock {FAST-VQA}: Efficient end-to-end video quality assessment with fragment sampling.
\newblock In \emph{European Conference on Computer Vision}, 2022.

\bibitem[Wu et~al.(2023)Wu, Zhang, Liao, Chen, Hou, Wang, Sun, Yan, and Lin]{wu2023dover}
Haoning Wu, Erli Zhang, Liang Liao, Chaofeng Chen, Jingwen Hou, Annan Wang, Wenxiu Sun, Qiong Yan, and Weisi Lin.
\newblock Exploring video quality assessment on user generated contents from aesthetic and technical perspectives.
\newblock In \emph{Proceedings of the IEEE/CVF International Conference on Computer Vision}, pages 20144--20154, 2023.

\bibitem[Wu et~al.(2024)Wu, Yang, Sun, Zhang, Li, and Zhang]{wu2024seesr}
Rongyuan Wu, Tao Yang, Lingchen Sun, Zhengqiang Zhang, Shuai Li, and Lei Zhang.
\newblock Seesr: Towards semantics-aware real-world image super-resolution.
\newblock In \emph{Proceedings of the IEEE/CVF conference on computer vision and pattern recognition}, pages 25456--25467, 2024.

\bibitem[Wu et~al.(2026)Wu, Sun, Zhang, Kong, Zhao, Wang, and Zhang]{wu2026vosr}
Rongyuan Wu, Lingchen Sun, Zhengqiang Zhang, Xiangtao Kong, Jixin Zhao, Shihao Wang, and Lei Zhang.
\newblock Vosr: A vision-only generative model for image super-resolution.
\newblock In \emph{Proceedings of the IEEE/CVF Conference on Computer Vision and Pattern Recognition}, 2026.

\bibitem[Wu et~al.(2025)Wu, Sun, Zhou, Fu, Cong, Dong, Zhang, Tang, Chen, and Wei]{wu2025omgsr}
Zhiqiang Wu, Zhaomang Sun, Tong Zhou, Bingtao Fu, Ji Cong, Yitong Dong, Huaqi Zhang, Xuan Tang, Mingsong Chen, and Xian Wei.
\newblock Omgsr: You only need one mid-timestep guidance for real-world image super-resolution, 2025.

\bibitem[Xie et~al.(2025)Xie, Liu, Zhou, Zhao, Zhou, Zhang, Zhang, Yang, Yang, and Tai]{xie2025star}
Rui Xie, Yinhong Liu, Penghao Zhou, Chen Zhao, Jun Zhou, Kai Zhang, Zhenyu Zhang, Jian Yang, Zhenheng Yang, and Ying Tai.
\newblock Star: Spatial-temporal augmentation with text-to-video models for real-world video super-resolution.
\newblock \emph{arXiv preprint arXiv:2501.02976}, 2025.

\bibitem[Xu et~al.(2023)Xu, Zhang, Cai, Rezatofighi, Yu, Tao, and Geiger]{unimatch}
Haofei Xu, Jing Zhang, Jianfei Cai, Hamid Rezatofighi, Fisher Yu, Dacheng Tao, and Andreas Geiger.
\newblock Unifying flow, stereo and depth estimation.
\newblock \emph{IEEE Transactions on Pattern Analysis and Machine Intelligence}, 2023.

\bibitem[Xu et~al.(2024)Xu, Park, Zhang, Zhou, Shechtman, Liu, Huang, and Liu]{xu2024videogigagan}
Yiran Xu, Taesung Park, Richard Zhang, Yang Zhou, Eli Shechtman, Feng Liu, Jia-Bin Huang, and Difan Liu.
\newblock Videogigagan: Towards detail-rich video super-resolution.
\newblock \emph{arXiv preprint arXiv:2404.12388}, 2024.

\bibitem[Xue et~al.(2025)Xue, Zhang, Hu, He, Chen, Cai, Wang, Wang, Liu, Li, et~al.]{xue2025ultravideo}
Zhucun Xue, Jiangning Zhang, Teng Hu, Haoyang He, Yinan Chen, Yuxuan Cai, Yabiao Wang, Chengjie Wang, Yong Liu, Xiangtai Li, et~al.
\newblock Ultravideo: High-quality uhd video dataset with comprehensive captions.
\newblock \emph{arXiv preprint arXiv:2506.13691}, 2025.

\bibitem[Yang et~al.(2022)Yang, Wu, Shi, Lao, Gong, Cao, Wang, and Yang]{yang2022maniqa}
Sidi Yang, Tianhe Wu, Shuwei Shi, Shanshan Lao, Yuan Gong, Mingdeng Cao, Jiahao Wang, and Yujiu Yang.
\newblock Maniqa: Multi-dimension attention network for no-reference image quality assessment.
\newblock In \emph{Proceedings of the IEEE/CVF conference on computer vision and pattern recognition}, pages 1191--1200, 2022.

\bibitem[Yang et~al.(2021)Yang, Xiang, Zeng, and Zhang]{yang2021realvsr}
Xi Yang, Wangmeng Xiang, Hui Zeng, and Lei Zhang.
\newblock Real-world video super-resolution: A benchmark dataset and a decomposition based learning scheme.
\newblock In \emph{Proceedings of the IEEE/CVF international conference on computer vision}, pages 4781--4790, 2021.

\bibitem[Yang et~al.(2024{\natexlab{a}})Yang, He, Ma, and Zhang]{yang2024motion}
Xi Yang, Chenhang He, Jianqi Ma, and Lei Zhang.
\newblock Motion-guided latent diffusion for temporally consistent real-world video super-resolution.
\newblock In \emph{European Conference on Computer Vision}, pages 224--242. Springer, 2024{\natexlab{a}}.

\bibitem[Yang et~al.(2024{\natexlab{b}})Yang, Teng, Zheng, Ding, Huang, Xu, Yang, Hong, Zhang, Feng, et~al.]{yang2024cogvideox}
Zhuoyi Yang, Jiayan Teng, Wendi Zheng, Ming Ding, Shiyu Huang, Jiazheng Xu, Yuanming Yang, Wenyi Hong, Xiaohan Zhang, Guanyu Feng, et~al.
\newblock Cogvideox: Text-to-video diffusion models with an expert transformer.
\newblock \emph{arXiv preprint arXiv:2408.06072}, 2024{\natexlab{b}}.

\bibitem[Yi et~al.(2019)Yi, Wang, Jiang, Jiang, and Ma]{yi2019UDM10}
Peng Yi, Zhongyuan Wang, Kui Jiang, Junjun Jiang, and Jiayi Ma.
\newblock Progressive fusion video super-resolution network via exploiting non-local spatio-temporal correlations.
\newblock In \emph{Proceedings of the IEEE/CVF international conference on computer vision}, pages 3106--3115, 2019.

\bibitem[Yue et~al.(2023)Yue, Wang, and Loy]{yue2023resshift}
Zongsheng Yue, Jianyi Wang, and Chen~Change Loy.
\newblock Resshift: Efficient diffusion model for image super-resolution by residual shifting.
\newblock \emph{arXiv preprint arXiv:2307.12348}, 2023.

\bibitem[Zhang et~al.(2018)Zhang, Isola, Efros, Shechtman, and Wang]{zhang2018lpips}
Richard Zhang, Phillip Isola, Alexei~A Efros, Eli Shechtman, and Oliver Wang.
\newblock The unreasonable effectiveness of deep features as a perceptual metric.
\newblock In \emph{Proceedings of the IEEE conference on computer vision and pattern recognition}, pages 586--595, 2018.

\bibitem[Zhou et~al.(2024)Zhou, Yang, Wang, Luo, and Loy]{zhou2024upscale}
Shangchen Zhou, Peiqing Yang, Jianyi Wang, Yihang Luo, and Chen~Change Loy.
\newblock Upscale-a-video: Temporal-consistent diffusion model for real-world video super-resolution.
\newblock In \emph{Proceedings of the IEEE/CVF Conference on Computer Vision and Pattern Recognition}, pages 2535--2545, 2024.

\bibitem[Zhuang et~al.(2025)Zhuang, Guo, Cai, Li, Liu, Yuan, and Xue]{zhuang2025flashvsr}
Junhao Zhuang, Shi Guo, Xin Cai, Xiaohui Li, Yihao Liu, Chun Yuan, and Tianfan Xue.
\newblock Flashvsr: Towards real-time diffusion-based streaming video super-resolution.
\newblock \emph{arXiv preprint arXiv:2510.12747}, 2025.

\end{thebibliography}
\end{document}